\documentclass[twocolumn]{fairmeta}
\usepackage[most]{tcolorbox}

\usepackage{amsmath}
\usepackage{amssymb}

 \usepackage{tabularx,colortbl}

\usepackage{cuted}
\usepackage{pifont,xspace,tikz}
\usepackage{multirow}
\setcitestyle{numbers,square}
\usepackage{enumitem,placeins}
\setlist[itemize]{topsep=4pt,itemsep=2pt,parsep=0pt,partopsep=0pt}
\patchcmd{\mymaketitle}
  {\includegraphics[width=2.6cm]{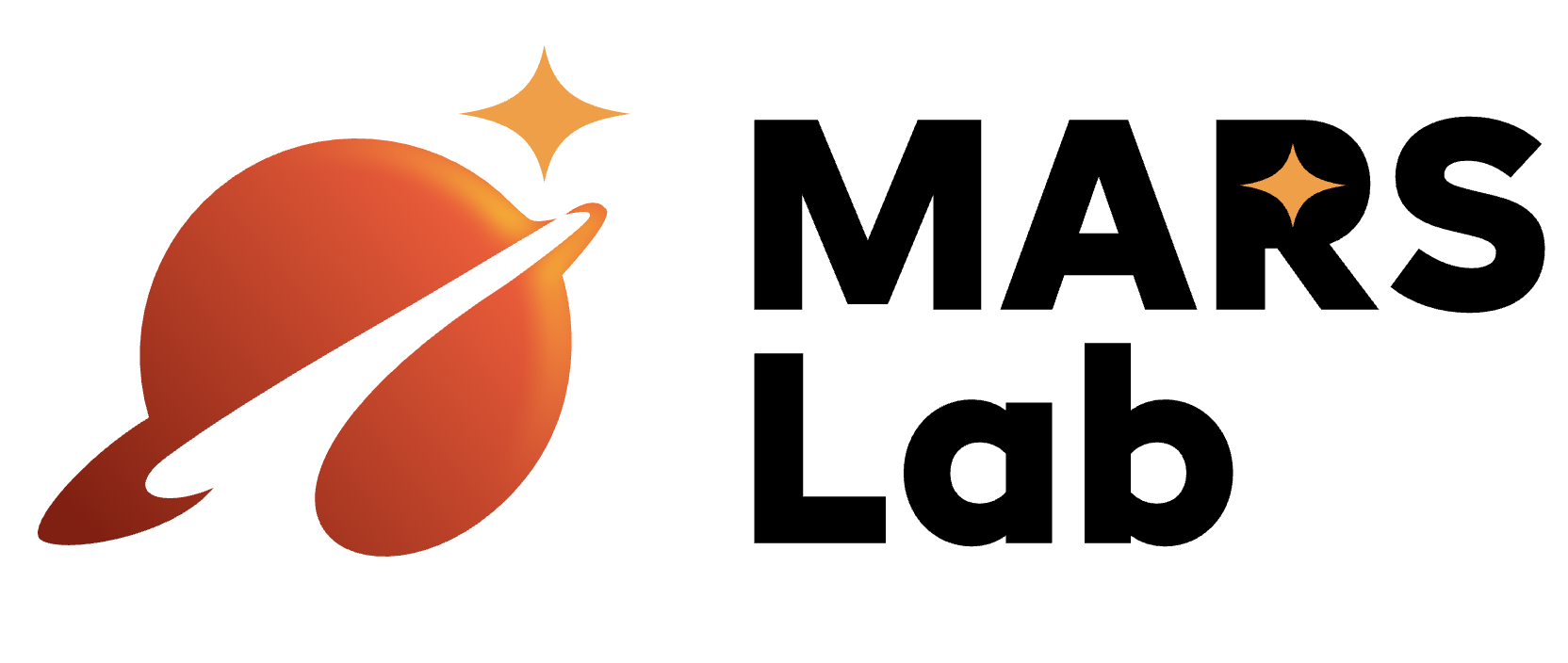}}
  {\raisebox{0.36cm}{\includegraphics[height=0.40cm]{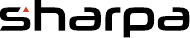}}\hspace{0.6cm}\includegraphics[width=2.6cm]{assets/mars_lablogo.png}}
  {}{\PackageWarning{paper}{Sharpa logo patch failed}}

\title{Humanoid World: A Comprehensive Benchmark for Humanoid Loco-Manipulation from Simulation to the Real World}

\author[1,*]{Kuangji Zuo}
\author[1,*]{Jiaqi Bai}
\author[1,*]{Zhuoyuan Yu}
\author[2]{Wenqi Liang}
\author[1]{Chuhao Zhou}
\author[1]{Bofan Lyu}
\author[1]{Hengyu Dai}
\author[1]{Junpeng Zhang}
\author[1]{Tong Li}
\author[1]{Yiyan He}
\author[1]{Zhiqin Zhang}
\author[1]{Fengrui Huang}
\author[1]{Wenrui Hu}
\author[1]{Daoyuan Zhu}
\author[1]{Yuhang Zhang}
\author[3]{Yuman Gao}
\author[1]{Jindou Jia}
\author[1,\dagger]{Jiahua Dong}
\author[1,4,\dagger]{Jianfei Yang}

\affiliation[1]{MARS Lab, Nanyang Technological University}
\affiliation[2]{University of Trento}
\affiliation[3]{Sharpa}
\affiliation[4]{Singapore’s Embodied AI Centre}
\contribution[*]{Equal contribution}
\contribution[\dagger]{Corresponding authors}

\abstract{
Humanoid robots need to coordinate locomotion, posture, and dexterous hand actions in human environments, yet collecting demonstrations by teleoperation is costly and hard to scale across embodiments. Simulation is a scalable alternative, but existing humanoid benchmarks assemble scenes from modeled assets rather than real deployment spaces, lack visual and geometric fidelity, focus on rigid and articulated objects, and rarely support cross-embodiment or cross-scene evaluation. 
To address these challenges, we propose Humanoid World, a comprehensive sim-to-real benchmark for whole-body loco-manipulation and dexterous manipulation. 
Specifically, we reconstruct 50 scenes from real-world homes, hotels, restaurants, and offices with LiDAR and 3D Gaussian Splatting, and a coding agent builds 1K physically validated assets spanning rigid, articulated, deformable, granular, and liquid interactions. A coding agent also generates demonstrations in these scenes, physically verifying each stage and reusing validated skills across tasks and embodiments. The benchmark provides 100 tasks for G1 and H2, including 40 foundational interaction, 20 dexterous manipulation, and 40 long-horizon compositional tasks, and supports within-scene, cross-scene, and sim-to-real evaluation. On Humanoid World, representative imitation-learning policies, vision-language-action models, and world action models struggle with long-horizon execution and dexterous manipulation and achieve limited success in unseen scenes. On the real Unitree G1, policies trained in simulation transfer zero-shot to foundational interaction tasks, whereas long-horizon compositional tasks require few-shot fine-tuning on real demonstrations for deployment.
}

\patchcmd{\mymaketitle}{\vskip 0.5cm}{\vskip 0.2cm}{}{\PackageWarning{paper}{Contact spacing patch failed}}
\patchcmd{\mymaketitle}{\tcbset{bottom=0.5cm}}{\tcbset{bottom=0.8cm}}{}{\PackageWarning{paper}{Title box padding patch failed}}
\DeclareRobustCommand{\corrauthors}{%
  \email{jianfei.yang@ntu.edu.sg}, \email{dongjiahua1995@gmail.com}, \email{kuangji001@e.ntu.edu.sg}.\par\vspace{6pt}%
}
\correspondence{\corrauthors} \metadata[Project page]{\href{https://humanoidworld.github.io/}{\texttt{https://humanoidworld.github.io/}}}

\begin{document}

\maketitle

\begin{figure*}[t]
\centering\includegraphics[width=\textwidth]{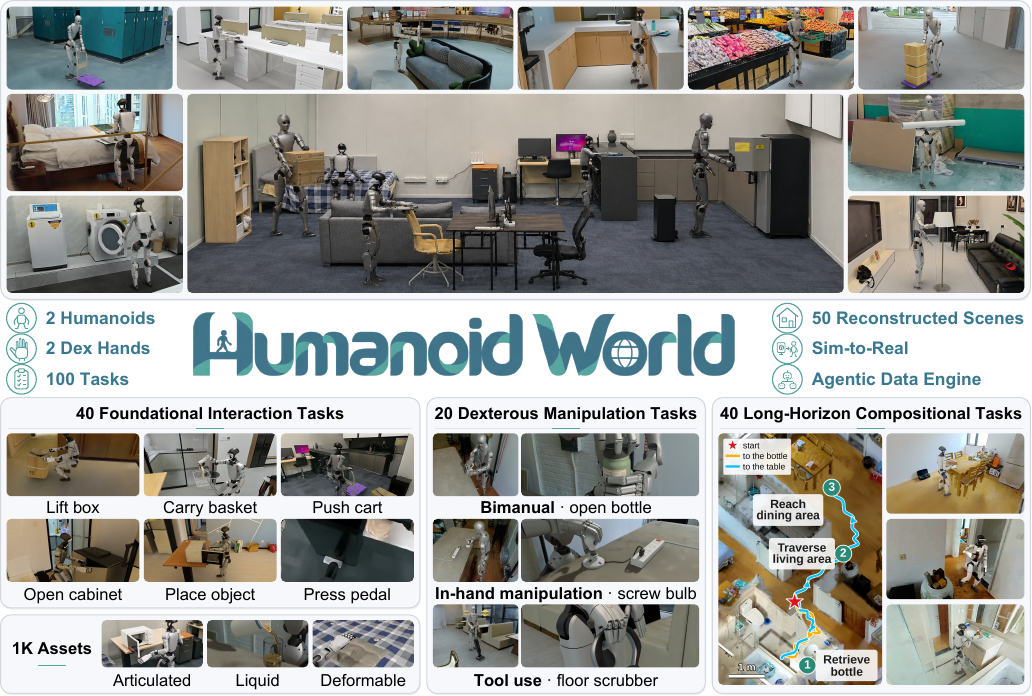}
\vspace{-7.1mm}
\caption{Overview of Humanoid World. It comprises 100 tasks across 50 reconstructed scenes and 1K interactive assets, with G1-Inspire and H2-Sharpa configurations. Lower panels show example foundational, dexterous, and long-horizon tasks and articulated, liquid, and deformable assets. In the long-horizon example, the robot carries a bottle from the bathroom through the living area to the dining table.}
\label{fig:overview}\vspace{-1.0\baselineskip}
\end{figure*}

\section{Introduction}
Humanoid robots perform diverse tasks in environments designed for people~\citep{okami2024,he2024omnih2o,ze2025twist,sonic2025}, which requires coordinating locomotion, whole-body posture, and dexterous hand actions. Unlike fixed-base arms, a humanoid must coordinate locomotion, posture changes, and hand-object interaction while maintaining balance~\citep{humanoidmimicgen2026,lyu2026adapt}. Imitation-learning policies~\citep{jia2026ode} and robot foundation models such as vision-language-action models~\citep{nvidia2026grootn17,pi2025pi05,zuo2026gaze2act,wei2026psi0} and world action models~\citep{ye2026dreamzero,yuan2026fastwam,zuo2026deltaflow,ma2026dit4dit} show strong potential for learning such skills, but further progress depends on large and diverse interaction data. Teleoperation, however, must capture this whole-body and multi-finger coordination in real time, making collection far more labor-intensive than for fixed-base arms and hard to scale. Differences in body dimensions and dexterous-hand structures across robots also require embodiment-specific adaptation, which further raises the cost of cross-embodiment data collection~\citep{humanoidmimicgen2026}.

Simulation offers a scalable path through automatic demonstration generation, but the generated demonstrations differ substantially from reality in visual appearance, metric geometry, and object and robot dynamics, which limits sim-to-real deployment of policies trained on them~\citep{simpler2024,simfoundry2026}. This gap arises because simulated scenes are typically assembled from modeled assets rather than reconstructed from actual deployment spaces~\citep{nasiriany2026robocasa365,bigym2024}. Although humanoid benchmarks such as HumanoidBench~\citep{sferrazza2024humanoidbench}, HumanoidMimicGen~\citep{humanoidmimicgen2026}, SIMPLE~\citep{wei2026simple}, and HumanoidArena \citep{wang2026humanoidare} support humanoid policy learning, their scenes and assets are not reconstructed from real environments and lack visual and geometric fidelity, hindering sim-to-real deployment. Moreover, their task suites focus on rigid and articulated interactions, leaving deformable objects, granular materials, and liquids underexplored (see Tab.~\ref{tab:comparison}). They also rarely support cross-embodiment evaluation, high-DoF dexterous manipulation, or cross-scene generalization.

\providecommand{\cmpOk}{\textcolor{cmpDarkGreen}{\ding{51}}}

\providecolor{cmpDarkGreen}{RGB}{0,120,60}
\providecolor{cmpRed}{RGB}{211,47,47}

\providecommand{\xmarkg}{\textcolor{gray}{\ding{55}}\xspace}
\providecommand{\cmark}{\textcolor{cmpDarkGreen}{\ding{51}}}
\providecommand{\cmpOk}{\textcolor{cmpDarkGreen}{\ding{51}}}
\providecolor{cmpHdrFill}{HTML}{F1F4F7}
\providecolor{cmpHiFill}{HTML}{E4F2EE}
\providecolor{cmpT}{HTML}{4C78A8}
\providecolor{cmpU}{HTML}{D9730D}
\providecolor{cmpA}{HTML}{3E9B4F}
\providecolor{cmpD}{HTML}{8E5EA2}
\providecolor{cmpG}{HTML}{C79200}
\providecolor{cmpL}{HTML}{2B9CC8}
\providecolor{cmpW}{HTML}{2F9C95}
\providecolor{cmpC}{HTML}{D8504D}

\providecommand{\cmpTag}[2]{\tikz[baseline={([yshift=-0.3em]n.center)}]\node[circle,fill=#1,text=white,inner sep=0pt,minimum size=1.15em,font=\scriptsize\bfseries,anchor=center] (n) {#2};}

\providecommand{\cmpSep}{\hspace{3pt}}
\providecommand{\tgT}{\cmpTag{cmpT}{T}}
\providecommand{\tgU}{\cmpTag{cmpU}{U}}
\providecommand{\tgA}{\cmpTag{cmpA}{A}}
\providecommand{\tgD}{\cmpTag{cmpD}{D}}
\providecommand{\tgG}{\cmpTag{cmpG}{G}}
\providecommand{\tgL}{\cmpTag{cmpL}{L}}
\providecommand{\tgW}{\cmpTag{cmpW}{W}}
\providecommand{\tgC}{\cmpTag{cmpC}{C}}

\begin{table*}[t]
\centering
\caption[Comparison of humanoid manipulation benchmarks.]{Comparison of humanoid manipulation benchmarks. Real-scene reconstruction indicates how the static scene is reconstructed from real images or scans. Appearance gives the method for scene visuals, and Geometry gives the source of collision geometry. Dexterous manipulation DoF is the number of actuated finger DoF per hand. Zero-shot denotes deploying policies trained on simulated demonstrations without task-specific real data. Few-shot denotes further fine-tuning these policies on a few real demonstrations. \textbf{Tag}: Non-rigid: \mbox{\tgD\hspace{3pt}Deformable}, \mbox{\tgG\hspace{3pt}Granular}, \mbox{\tgL\hspace{3pt}Liquid}. Demonstrations: \mbox{\tgT\hspace{3pt}Teleoperation}, \mbox{\tgU\hspace{3pt}Automatic generation}, \mbox{\tgA\hspace{3pt}Agentic generation}. Generalization: \mbox{\tgW\hspace{3pt}Within-scene variation}, \mbox{\tgC\hspace{3pt}Cross-scene (held-out scenes)}. \xmarkg{} denotes not supported.}
\label{tab:comparison}\vspace{-10pt}

\begingroup
\footnotesize
\setlength{\tabcolsep}{0.8pt}
\renewcommand{\arraystretch}{1.3}
\setlength{\aboverulesep}{0pt}
\setlength{\belowrulesep}{0pt}
\setlength{\textwidth}{540pt}

\newcolumntype{C}[1]{>{\centering\arraybackslash}p{#1}}
\renewcommand{\tabularxcolumn}[1]{p{#1}}

\newcommand{\cmpStack}[1]{{\renewcommand{\arraystretch}{1.0}\begin{tabular}[c]{@{}c@{}}\rule{0pt}{1.15em}#1\rule[-0.65em]{0pt}{0pt}\end{tabular}}}

\newcommand{\cmpHead}[1]{{\bfseries\sffamily\fontsize{7}{10}\selectfont #1}}
\newcommand{\cmpGroup}{\cmpHead{\renewcommand{\arraystretch}{1.0}\begin{tabular}[c]{@{}C{0.078\textwidth}@{\hspace{1.6pt}}C{0.082\textwidth}@{}}\multicolumn{2}{c}{\rule{0pt}{1.15em}Real-Scene Reconstruction}\\[-\cmidrulewidth]\cmidrule(lr){1-2}Appearance & Geometry\rule[-0.65em]{0pt}{0pt}\end{tabular}}}

\resizebox{\linewidth}{!}{%
\begin{tabularx}{\textwidth}{@{\hspace{\tabcolsep}}>{\raggedright\arraybackslash\hspace*{3pt}}m{0.18\textwidth}C{0.042\textwidth}C{0.076\textwidth}C{0.078\textwidth}C{0.082\textwidth}C{0.066\textwidth}C{0.076\textwidth}C{0.07\textwidth}C{0.104\textwidth}C{0.095\textwidth}>{\centering\arraybackslash}X@{\hspace{\tabcolsep}}}
\specialrule{1.1pt}{0pt}{0pt}
\rowcolor{cmpHdrFill}[1.1pt][1.1pt]
\multicolumn{1}{C{0.18\textwidth}}{\cmpHead{Benchmark}}
& \cmpHead{Tasks}
& \cmpHead{\cmpStack{Bipedal\\Loco-Manip.}}
& \multicolumn{2}{c}{\cmpGroup}
& \cmpHead{\cmpStack{Multi-\\Humanoid}}
& \cmpHead{\cmpStack{Dexterous\\ Manip. (DoF)}}
& \cmpHead{Non-Rigid}
& \cmpHead{Demonstrations}
& \cmpHead{Generalization}
& \cmpHead{\cmpStack{Bipedal\\Sim-to-Real}} \\
\specialrule{0.6pt}{0pt}{0pt}
\noalign{\vskip2.5pt}
RoboCasa Tabletop \citep{nvidia2026grootn17} & 24 & \xmarkg & \xmarkg & \xmarkg & \xmarkg & 6 & \xmarkg & \tgU & \xmarkg & \xmarkg \\
RealMirror \citep{tai2025realmirror} & 5 & \xmarkg & 3DGS & \xmarkg & \xmarkg & 6 & \xmarkg & \tgT & \xmarkg & \xmarkg \\
Labimus~\citep{labimus2026} & 7 & \xmarkg & \xmarkg & \xmarkg & \xmarkg & 6 & \tgG & \tgT & \tgW & \xmarkg \\
\noalign{\vskip2.5pt}
\specialrule{0.6pt}{0pt}{0pt}
\noalign{\vskip2.5pt}
HumanoidBench~\citep{sferrazza2024humanoidbench} & 27 & \cmpOk & \xmarkg & \xmarkg & \cmpOk & 18 & \xmarkg & \xmarkg & \xmarkg & \xmarkg \\
HumanoidMimicGen~\citep{humanoidmimicgen2026} & 9 & \cmpOk & \xmarkg & \xmarkg & \xmarkg & 3-Finger & \xmarkg & \tgU & \tgW & Co-Training \\
SIMPLE~\citep{wei2026simple} & 60 & \cmpOk & \xmarkg & \xmarkg & \xmarkg & 3-Finger & \xmarkg & \tgT\cmpSep\tgU & \tgW & Zero-Shot \\
HumanoidArena \citep{wang2026humanoidare} & 7 & \cmpOk & \xmarkg & \xmarkg & \xmarkg & 3-Finger & \xmarkg & \tgT & \tgW & \xmarkg \\
\noalign{\vskip2.5pt}
\specialrule{0.6pt}{0pt}{0pt}
\rowcolor{cmpHiFill}[1.1pt][1.1pt]
\textbf{Humanoid World} (\textbf{Ours}) & \textbf{100} & \cmpOk & 3DGS & \cmpStack{LiDAR\\Scan} & \cmpOk & \textbf{6 / 22} & \tgD\cmpSep\tgG\cmpSep\tgL & \tgA & \tgW\cmpSep\tgC & \cmpStack{Zero-Shot,\\Few-Shot} \\
\specialrule{1.1pt}{0pt}{0pt}
\end{tabularx}%
}
\endgroup
\vspace{-\baselineskip}\end{table*}

To address these limitations, as illustrated in Fig.~\ref{fig:overview}, we propose \textbf{Humanoid World}, a comprehensive sim-to-real benchmark for whole-body loco-manipulation and dexterous manipulation that is constructed from the real world. Specifically, we reconstruct 50 scenes from homes, hotels, restaurants, and offices in everyday use, combining metric geometry from LiDAR with appearance reconstruction based on 3D Gaussian Splatting. A coding agent builds physical models for 1K interactive assets, each aligned with its real-world counterpart, calibrated to match its dynamics, and tested during task execution to ensure geometric and physical fidelity. Integrated with the Newton physics engine~\citep{newtonphysics}, these assets support rigid, articulated, deformable, granular, and liquid interactions. A coding agent also generates whole-body and dexterous demonstrations in these scenes (Sec.~\ref{sec:method}). It divides each task into interaction stages, physically verifies every stage, and reuses validated skills across tasks and embodiments. To evaluate humanoid loco-manipulation, Humanoid World provides 100 tasks in three groups. Forty foundational interaction tasks each center on one primary whole-body interaction; 40 long-horizon compositional tasks chain these interactions into extended activities, both within a room and across connected rooms; and 20 dexterous manipulation tasks, spanning bimanual manipulation, in-hand manipulation, and tool use, push the benchmark beyond whole-body loco-manipulation toward hand-object interaction. We support G1 with Inspire hands and H2 with Sharpa Wave hands for both training and evaluation.
Our evaluation covers within-scene generalization over visual, spatial, geometric, and robot initial-state variations, cross-scene generalization of a loco-manipulation skill from one simulated scene to unseen scenes, and sim-to-real deployment on the real Unitree G1, both zero-shot and after few-shot fine-tuning on real demonstrations. 

We benchmark representative imitation-learning policies, vision-language-action models, and world action models on all three task groups and both embodiments. 
The evaluated vision-language-action and world action models can transport a basket in the training scene, yet none completes the same task in an unseen scene. Dexterous manipulation is difficult even in the training scene, where these models open a bottle in only 10--42\% of trials. On the longest cross-room task, both vision-language-action models succeed in just 2 of 50 trials. Stage-wise progress reveals failures at different points along the route. On the real G1, both models transfer zero-shot to three foundational tasks, but succeed on pedal-bin disposal only after fine-tuning on ten real demonstrations.

Our contributions are as follows:
\begin{itemize}[nosep,leftmargin=1.15em,before=\small]
\item We propose a comprehensive sim-to-real benchmark named Humanoid World for whole-body loco-manipulation and dexterous manipulation, comprising 100 tasks, 50 scenes reconstructed from the real world, 1K interactive assets, and two humanoid embodiments.

\item We design a comprehensive suite of 100 tasks to evaluate humanoid loco-manipulation performance, consisting of 40 foundational interaction tasks, 40 long-horizon compositional tasks, and 20 dexterous manipulation tasks.

\item We propose Humanoid Composer, an agentic framework for generating demonstrations of whole-body loco-manipulation and dexterous manipulation in simulation.

\item We establish three evaluation settings to examine policy generalization, namely within-scene generalization, cross-scene generalization, and sim-to-real deployment.

\end{itemize}

\section{Related Work}
\noindent\textbf{Humanoid manipulation benchmarks.} Tabletop benchmarks~\citep{nasiriany2024robocasa,nasiriany2026robocasa365,nvidia2026grootn17,tai2025realmirror,labimus2026} evaluate upper-body dexterous manipulation with a fixed lower body and thus do not test whole-body control.
Loco-manipulation benchmarks~\citep{sferrazza2024humanoidbench,humanoidmimicgen2026,wei2026simple,wang2026humanoidare,humanoidtoolbench2026} add walking and balance, but most offer limited hand dexterity, such as three-finger hands~\citep{humanoidmimicgen2026,wei2026simple} or binary open-close commands~\citep{wang2026humanoidare}.
Their scenes use modeled assets with only rigid and articulated objects, and most support a single embodiment without testing unseen scenes.
Humanoid World instead provides 100 foundational, long-horizon, and dexterous tasks in 50 scenes reconstructed from the real world, with deformable, granular, and liquid materials, and cross-scene evaluation (Tab.~\ref{tab:comparison}).

\noindent\textbf{Robot learning from simulation.} Learning from simulated data requires both realism and scale.
Real-to-sim methods improve realism by matching simulated images to real ones~\citep{simpler2024}, rendering real scenes with 3D \textit{Gaussian} Splatting~\citep{gaussiansplatting2023,qureshi2025splatsim,li2024robogsim}, or building digital twins and cousins~\citep{torne2024rialto,dai2024acdc,simfoundry2026}, but mostly target fixed-base arms in tabletop workspaces rather than room-scale scenes. For scale, source-demonstration methods adapt a few teleoperated demonstrations to new configurations~\citep{mandlekar2023mimicgen,jiang2025dexmimicgen,humanoidmimicgen2026} but still need teleoperation for each task and embodiment, while program-generation methods let language models and coding agents write robot programs~\citep{codeaspolicies2022,wang2024gensim,chen2026robotwin,jing2025humanoidgen,aspire2026,dexagent2026,eureka2023} but mainly target arms or humanoid upper bodies in modeled scenes.
Zero-HLM~\citep{zerohlm2026} combines both lines for humanoids, yet each new task still requires teleoperation.
Humanoid World uses a coding agent to generate whole-body and dexterous demonstrations in 50 reconstructed scenes, physically verifying each stage and reusing validated skills across tasks, so its demonstrations do not rely on teleoperated data.

\section{Humanoid World Benchmark}

\subsection{Real-to-Sim Scene Reconstruction}
\label{sec:reconstruction}
Each scene is reconstructed from a real location, giving every policy a simulated counterpart of its deployment space (Fig.~\ref{fig:overview}). We capture each location with a Hesai Kosmo One spatial camera, which records synchronized LiDAR scans and calibrated images. Task objects are separated from the static reconstruction and modeled as interactive assets (Sec.~\ref{sec:assets}). 
We characterize each reconstruction by its visual and geometric fidelity. All data were captured with the consent of site owners or operators, and personally identifiable information—including faces, documents, and photographs—was removed from the reconstructions. User-study participants gave informed consent and responded anonymously. Scenes, assets, tasks, demonstrations, and evaluation code will be publicly released for research use.

\begin{figure}[t]
\centering
\includegraphics[width=\columnwidth]{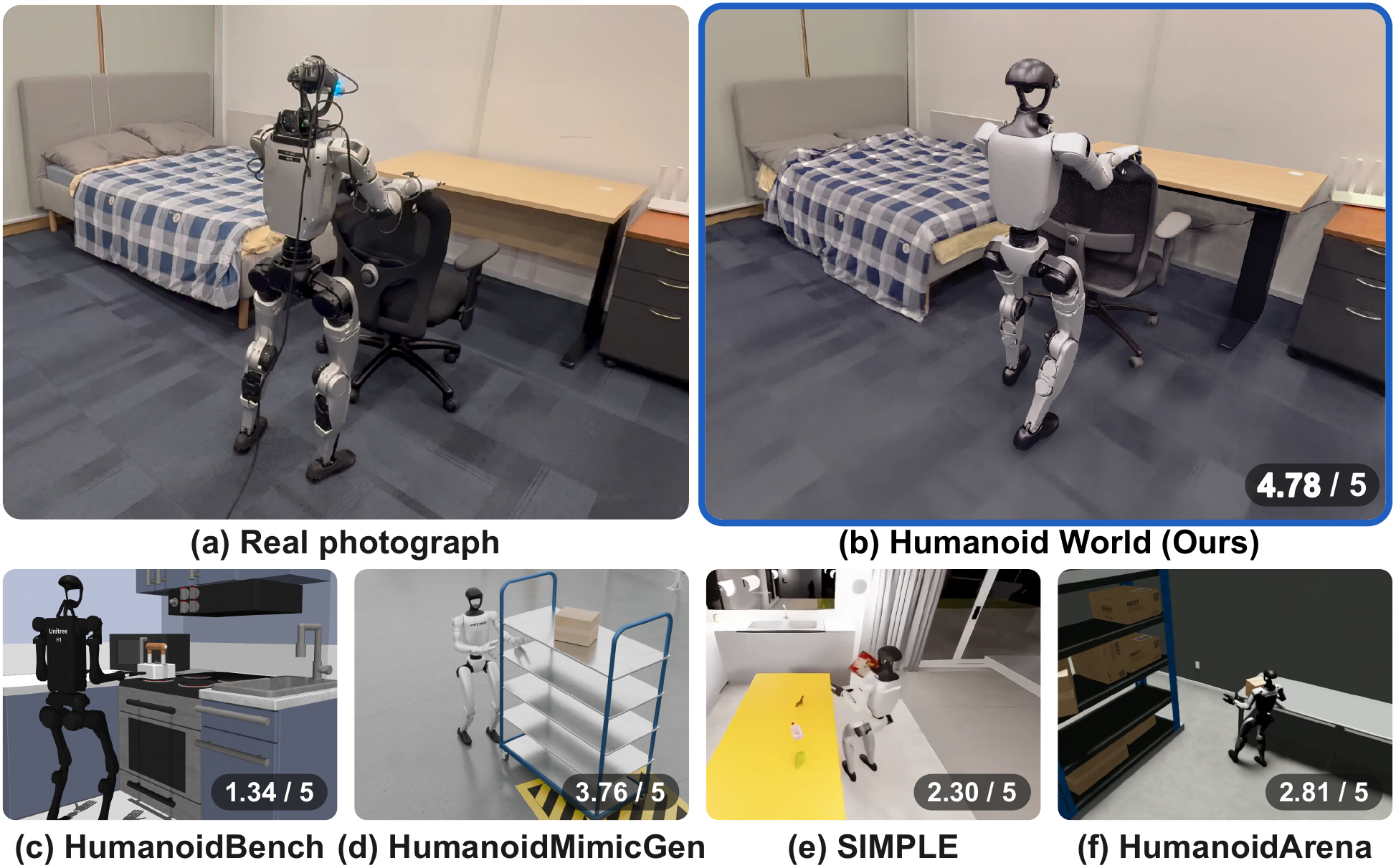}%
\vspace{-2mm}
\caption{Visual realism across humanoid simulation platforms. \textbf{(a)} A photograph of the real scene. \textbf{(b)} A simulated view of the same scene reconstructed in Humanoid World. \textbf{(c)-(f)} Published simulation examples from the humanoid platforms in Tab.~\ref{tab:comparison}. Across the 50 scenes in Humanoid World, PSNR is 25.74, SSIM is 0.92, and LPIPS is 0.18. Scores in \textbf{(b)--(f)} represent the mean realism ratings on a five-point Likert scale, given by 96 human participants. }
\label{fig:visual_realism}
\end{figure}

\textbf{Visual Fidelity} measures whether simulated robot views match what real cameras would capture. We reconstruct scene appearance with 3D Gaussian Splatting~\citep{gaussiansplatting2023} and render robot views along whole-body execution, including viewpoint changes induced by walking, squatting, and bending. For held-out real views, we render the corresponding simulated views with matched intrinsics and poses, and report PSNR, SSIM, and LPIPS over static regions, averaged per scene and then across the 50 scenes (Fig.~\ref{fig:visual_realism}). Following BEHAVIOR-1K~\citep{li2024behavior1k}, we further conduct a blinded user study in which 96 participants rate anonymized, shuffled views from our benchmark and other humanoid simulators on a scale from 1 (least realistic) to 5 (most realistic), using real photographs as references (Fig.~\ref{fig:visual_realism}). Fig.~\ref{fig:visual_realism} thus shows that our benchmark achieves high visual fidelity in both reconstruction metrics and human ratings.

\textbf{Geometric Fidelity} assesses whether distances, heights, and contact surfaces match the physical layout, which determines where a humanoid can stand, how far it must bend, and where contacts occur. LiDAR scanning achieves \textbf{millimeter-level} geometric accuracy and provides the metric layout and collision geometry of static structures such as walls, floors, and fixed furniture. The LiDAR-derived geometry is registered to the Gaussians in a shared metric frame, so that the surfaces the robot perceives coincide with those it physically contacts during whole-body execution.

\begin{figure*}[t]
\centering
\includegraphics[width=\textwidth]{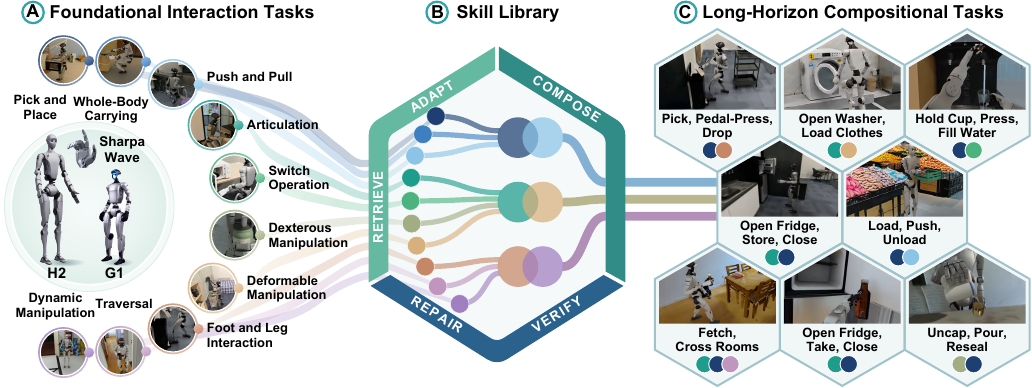}%
\vspace{-3mm}
\caption{\textbf{From foundational interactions to long-horizon compositional tasks.}
\textbf{(A)} Foundational interaction tasks on G1 and H2.
\textbf{(B)} Humanoid Composer retrieves and adapts validated skills from a shared library and composes them into programs.
\textbf{(C)} Long-horizon compositional tasks combine the foundational interactions into complete daily activities.
Colors denote the foundational interactions that a task combines.}
\label{fig:task_suit}
\end{figure*}

\subsection{Interactive Assets}
\label{sec:assets}
While reconstructed scenes determine what the robot sees and where it can move, interactive assets determine how the environment responds to its actions, since daily activities require objects to react correctly to contact and some materials to deform or flow~\citep{li2024behavior1k}. Built on the Newton physics engine~\citep{newtonphysics}, Humanoid World provides 1K interactive assets spanning rigid, articulated, deformable, granular, and liquid materials (Fig.~\ref{fig:overview}). A coding agent builds the collision geometry, joint structure, and material parameters of each asset, which then passes three validation steps before humanoid demonstration collection. Geometric alignment registers the asset to its reconstructed counterpart and sets its dimensions and joint ranges from measurements. Dynamics calibration sets measured masses and tunes contact and joint parameters, such as friction, damping, and articulation resistance, to match reference real interactions. Execution tests verify that the calibrated model reproduces the responses required by every task using the asset; in popcorn scooping, for example, individual pieces must move under contact, accumulate in the scoop, and spill when unsupported. Rendered observations follow the simulated states.

\subsection{Cross-Embodiment Humanoids}
\label{sec:demos}
Humanoids differ in height, limb length, and hand structure, resulting in different posture, reach, and grasp requirements for the same task. To support cross-embodiment evaluation, Humanoid World includes both Unitree G1 and Unitree H2 (Fig.~\ref{fig:overview} and Tab.~\ref{tab:supp_robots}), enabling policies and conclusions to be evaluated across body scales and hand designs. G1 is a compact humanoid equipped with Inspire hands that provide six active degrees of freedom (DoF) per hand, while H2 is a full-sized humanoid equipped with human-scale, five-fingered Sharpa Wave hands that provide 22 active DoF per hand. To accommodate these differences, tasks are defined using object states together with stage and success predicates, allowing the same task to be instantiated on either embodiment by adapting its initial states, reachable placements, and time limit. Each embodiment retains its native observation and action spaces, with demonstrations synchronizing robot-view images, body and hand proprioceptive states, and commanded body and hand actions. Hand commands are expressed in each robot's native joint space.

\begin{figure*}[!tbp]
\centering
\includegraphics[width=\textwidth]{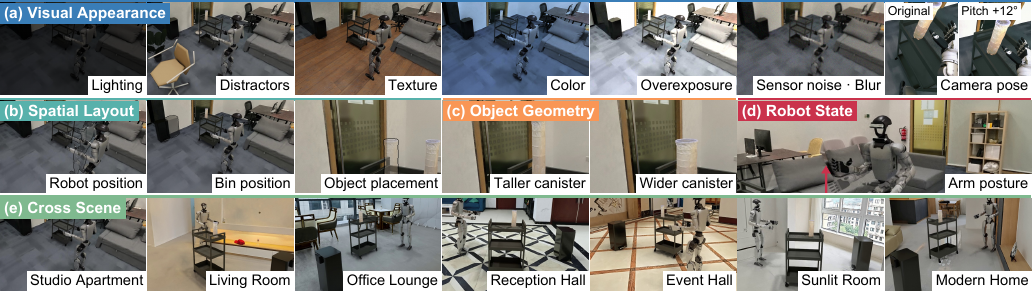}%
\vspace{-2mm}
\caption{Generalization protocols. \textbf{(a)-(d)} Within-scene tests vary visual conditions, spatial configurations, object geometry, and robot initial states. \textbf{(e)} Cross-scene tests move the same task and interaction objects to an unseen simulated scene. The policy remains frozen, with no retraining or target-scene fine-tuning.}
\label{fig:generalization}
\end{figure*}

\begin{table}[t]
\centering
\caption{\textbf{Humanoid embodiments.} Body joints are those in the policy state, and H2 includes two head joints. Actions are executed at 30\,Hz.}
\label{tab:supp_robots}\vspace{-2mm}
\footnotesize
\setlength{\tabcolsep}{4pt}
\begin{tabular}{@{}lcc@{}}
\toprule
 & G1 & H2 \\
\midrule
Size & Compact & Full-size \\
Body joints & 29 & 31 \\
Hand & Inspire & Sharpa Wave \\
Active DoF per hand & 6 & 22 \\
Policy cameras & Head, chest & Head, chest \\
State dimension & 44 & 78 \\
\bottomrule
\end{tabular}
\end{table}

For G1, simulation matches the real robot in calibrated dynamics, the SONIC whole-body controller~\citep{sonic2025}, the body and hand command interface, and onboard camera poses (Appendix~\ref{supp:real_setup}), enabling the paired evaluation in Sec.~\ref{sec:experiments}.

\subsection{Task Suite of Loco-Manipulation}
\label{sec:tasks}
To evaluate humanoid loco-manipulation performance, we define a suite of 100 tasks organized into three broad categories: 40 foundational interaction tasks, 40 long-horizon compositional tasks, and 20 dexterous manipulation tasks (Fig.~\ref{fig:overview}). Fig.~\ref{fig:task_suit} shows how the long-horizon compositional tasks build on the foundational interactions. Fig.~\ref{fig:task_suit}(A) presents the foundational interactions on G1 and H2. Humanoid Composer adds the skills verified on these interactions to a shared library, from which it retrieves, adapts, and composes them for later tasks (Fig.~\ref{fig:task_suit}(B)). The long-horizon compositional tasks combine several foundational interactions into one activity, and the colors in Fig.~\ref{fig:task_suit}(C) mark the interactions that each task combines. Each task specifies a language instruction, a scene with its objects and fixtures, an embodiment, a distribution of initial robot and object states, ordered skill stages with completion predicates, a task-level success predicate, and criteria for success rate and task progress.

$\triangleright$ \textbf{40 Foundational Interaction Tasks:}  Each task isolates one recurring whole-body or hand-object interaction, covering retrieval and placement, carrying and pushing, articulated-object actuation, and foot- and leg-actuated interaction, as presented in Fig.~\ref{fig:task_suit}(A) and Fig.~\ref{fig:overview}. Each task has one primary goal and includes the approach and completion motions needed to achieve it; in floor retrieval, for example, the robot must pick up the object and return to standing while holding it. These tasks require squatting, bending, reaching, and carrying objects between locations, testing the coordination of posture, locomotion, and balance with ongoing object interaction. 

$\triangleright$ \textbf{40 Long-Horizon Compositional Tasks} combine the foundational interactions into complete daily activities (Fig.~\ref{fig:task_suit}(C)), comprising 38 within-room and 2 cross-room tasks. Within-room tasks are completed inside a single room. In pedal-bin disposal, for example, the robot retrieves an object, carries it to the bin, holds the lid open with its foot while depositing the object, and then releases the pedal. This task combines two foundational interactions, Pick-and-Place and Foot \& Leg Interaction (Fig.~\ref{fig:task_suit}(C)). Such tasks test whether a policy can connect stages while preserving the conditions required by later stages. Cross-room tasks further extend the activity across connected rooms. As shown in Fig.~\ref{fig:overview}, one retrieval task starts at the bathroom door, passes through the living area, and ends when the robot places the bottle on the dining table.

$\triangleright$ \textbf{20 Dexterous Manipulation Tasks} extend the benchmark from whole-body loco-manipulation to fine-grained hand-object interaction, comprising bimanual manipulation, in-hand manipulation, and dexterous tool-use tasks. 
As shown in Fig.~\ref{fig:overview}, bimanual manipulation such as bottle opening and in-hand manipulation such as light-bulb installation and precision instrument assembly require precise finger coordination and contact-force control~\citep{ma2011dexterity}, while tool-use tasks such as hammering, popcorn scooping, water pouring, and operating a floor scrubber require the robot to control a held object that in turn acts on the environment. These tasks involve interaction with rigid, articulated, deformable, granular, and liquid materials and demand coordinated finger, wrist, arm, and body motion, and are mainly instantiated on H2, whose 22-DoF dexterous hands support independent control of five fingers.

\begin{figure*}[t]
\centering
\includegraphics[width=\textwidth]{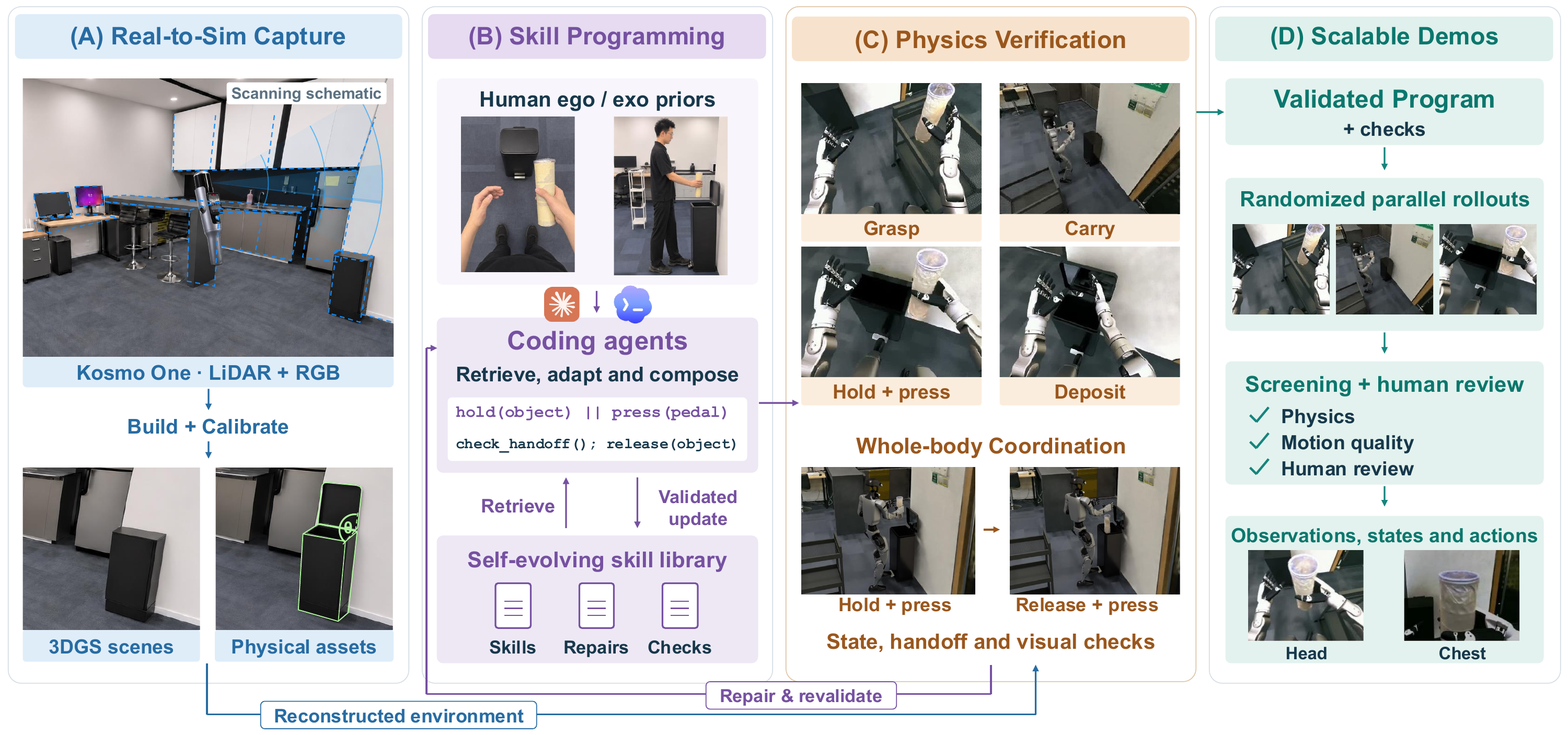}
\vspace{-7mm}
\caption{Demonstration collection with Humanoid Composer. \textbf{(A)} Real-to-sim scene and asset capture. \textbf{(B)} Coding agents can draw on first- and third-person human videos to plan grasps and whole-body movements. They reuse skills from a shared library and add new ones after verification. \textbf{(C)} Simulation checks state, handoff, and visuals; failures trigger repair, and validated skills update the library. \textbf{(D)} Frozen programs run in parallel under randomization; screened rollouts yield observations, states, and actions.}
\label{fig:generation}
\vspace{-2mm}
\end{figure*}

\subsection{Evaluation Protocol}
\label{sec:protocol}
\textbf{Evaluation Metrics:} 
We evaluate policy performance using two complementary metrics: success rate and task progress. Specifically, success rate measures the proportion of trials in which the task-level success predicate is satisfied within the allotted time. Task progress measures the fraction of task stages completed sequentially before the first stage failure, averaged across trials, providing a finer-grained assessment of partial completion and helping identify where task execution breaks down. Standard simulation evaluation uses 50 trials per policy and task. Only the initial poses vary, with small perturbations drawn from the same range as in the expert demonstrations. We report success rates for the ten tasks in Tab.~\ref{tab:simulation_results} and use task progress to analyze cross-room bottle retrieval (Fig.~\ref{fig:crossroom}). Our evaluation examines policy generalization across three settings, namely within-scene generalization, cross-scene generalization, and sim-to-real deployment.

$\triangleright$ \textbf{Within-Scene Generalization:} 
We evaluate generalization along four axes of variation within each scene~\citep{liu2023libero,zhang2026liberomax}. Visual variations modify lighting, textures, and distractor objects and introduce sensor noise, overexposure, and camera pose offsets (Fig.~\ref{fig:generalization}(a)). Spatial variations modify object placements and the robot's initial position and heading (Fig.~\ref{fig:generalization}(b)). Geometric variations replace assets with held-out instances of different shapes and sizes that preserve task-relevant functions (Fig.~\ref{fig:generalization}(c)), and robot initial-state variations perturb arm, wrist, and finger configurations under a fixed base pose (Fig.~\ref{fig:generalization}(d)). Task goals, success predicates, and policy checkpoints are kept fixed, and test configurations and assets are held out from training.

$\triangleright$ \textbf{Cross-Scene Generalization} assesses whether a loco-manipulation skill learned in one simulated scene can be executed in unseen scenes. 
For example, a pedal-bin disposal policy trained in a studio apartment is evaluated in unseen scenes such as an office lounge and an event hall (Fig.~\ref{fig:generalization}(e)).

$\triangleright$ \textbf{Sim-to-Real Generalization:}
Simulation-trained policies are evaluated on the real Unitree G1 either zero-shot or after few-shot fine-tuning on a few real demonstrations. To assess sim-to-real generalization, we evaluate identical policy checkpoints in simulation and the real world, using matched initial-state distributions and equivalent success criteria~\citep{chen2026robodojo}. Following SIMPLER~\citep{simpler2024}, we report the Pearson correlation between simulated and real success rates across the nine policy--task pairs in the three foundational tasks, the Mean Maximum Rank Violation (MMRV), which quantifies ranking disagreement weighted by real-world performance gaps, and the mean absolute difference between simulated and real success rates.

\section{Humanoid Composer}
\label{sec:method}

Humanoid Composer is an agentic data engine that generates demonstrations for whole-body and dexterous tasks by composing reusable skills and physically verifying each stage in simulation (Fig.~\ref{fig:generation}).

\looseness=-1\noindent\textbf{Skill planning.}
Given a task instruction, the agent divides it into interaction stages. Each stage specifies target objects, limb actions, and spatial relationships. The agent can use human videos~\citep{egoexo4d2023,egodex2025} as visual priors~\citep{vrb2023,okami2024,maniptrans2025}, termed Human2Sim2Humanoid priors (Appendix~\ref{supp:gen}), to reduce refinement iterations. First-person views show how people grasp objects, while third-person views show how they coordinate their limbs. The agent retrieves parameterized skills and execution records from a shared library. These are editable Markdown documents. Each skill specifies its inputs, applicability conditions, code, and verification criteria. Existing skills are adapted to the target embodiment. Missing ones are generated as code.

\noindent\textbf{Execution and verification.}
Skills are composed into programs under kinematic, reachability, and collision constraints. SONIC \citep{sonic2025} handles locomotion and balance on G1, and a similar controller does so on H2. Each stage is verified on simulator states. Completion checks test whether its objective is achieved. Transition checks test whether the next stage can start. For example, pouring requires at least 150\,mL of the initial 250\,mL in the cup and at most 10\,mL spilt. A failed check returns the stage and its state to the agent.

\noindent\textbf{Refinement.}
A vision-language model reviews rendered keyframes for awkward postures, long pauses, and poor limb coordination. The agent revises the code or parameters of the failed stage and first tests the revision on the configuration that caused the failure. A revision is accepted only if it improves success across randomized configurations without reducing success on validated interactions. The agent adds verified skills to the shared library for later tasks. It also records accepted repairs and failures and turns measurable quality issues into screening criteria. Human feedback goes through the same process.

\noindent\textbf{Collection.}
Validated programs run in parallel under randomized object placements and initial robot states. State checks, motion-quality screening, and human spot-checks reject failures, constraint violations, and unnatural executions. About 10\% of rollouts pass screening. Per-task human effort stays under two hours. Privileged simulator states used by programs and verifiers go unrecorded.

\section{Experiments}
\label{sec:experiments}
\begin{table*}[!t]
\centering
\vspace{-2mm}
\caption{Standard evaluation in simulation.}
\label{tab:simulation_results}
\footnotesize
\setlength{\tabcolsep}{2.2pt}
\renewcommand{\arraystretch}{1.25}
\setlength{\aboverulesep}{0pt}
\setlength{\belowrulesep}{0pt}
\resizebox{\textwidth}{!}{%
\begin{tabular}{l*{10}{c}}
\toprule
\rowcolor{metabg}
 & \multicolumn{7}{c}{G1 $\cdot$ Foundational interaction} & \multicolumn{1}{c}{G1 $\cdot$ Long-horizon} & \multicolumn{2}{c}{H2 $\cdot$ Dexterous manipulation} \\
\noalign{\vskip-\cmidrulewidth}\cmidrule(lr){2-8}\cmidrule(lr){9-9}\cmidrule(l){10-11}
\rowcolor{metabg}
\rule{0pt}{5.4ex}Policy & \shortstack{\vphantom{Fg}Fridge\\\vphantom{Fg}Opening} & \shortstack{\vphantom{Fg}Cabinet\\\vphantom{Fg}Closing} & \shortstack{\vphantom{Fg}Trolley\\\vphantom{Fg}Pushing} & \shortstack{\vphantom{Fg}Basket\\\vphantom{Fg}Transport} & \shortstack{\vphantom{Fg}Table\\\vphantom{Fg}Wiping} & \shortstack{\vphantom{Fg}Chair\\\vphantom{Fg}Positioning} & \shortstack{\vphantom{Fg}Garment\\\vphantom{Fg}Collection} & \shortstack{\vphantom{Fg}Pedal-Bin\\\vphantom{Fg}Disposal} & \shortstack{\vphantom{Fg}Bimanual Bottle\\\vphantom{Fg}Opening} & \shortstack{\vphantom{Fg}Bimanual\\\vphantom{Fg}Pouring} \\
\midrule
\mbox{ACT~\citep{zhao2023act}} & 70 & 74 & 46 & 86 & 6 & 26 & 84 & 16 & \textbf{78} & 12 \\
\mbox{FM-DiT~\citep{lipman2023flow}} & 28 & 12 & 54 & 72 & 10 & \textbf{74} & \textbf{94} & 32 & 12 & 50 \\
\mbox{FLASH~\citep{bai2026flash}} & 34 & 10 & 48 & 46 & 46 & 46 & 90 & 22 & 8 & 12 \\
\mbox{GR00T N1.7~\citep{nvidia2026grootn17}} & \textbf{74} & 84 & 72 & \textbf{88} & 40 & 58 & 80 & \textbf{66} & 10 & 26 \\
\mbox{$\Psi_0$~\citep{wei2026psi0}} & 58 & 76 & 66 & 86 & \textbf{66} & 38 & 74 & 64 & 42 & \textbf{68} \\
\mbox{Fast-WAM~\citep{yuan2026fastwam}} & 56 & \textbf{94} & \textbf{90} & \textbf{88} & 42 & 28 & 88 & 42 & 16 & 46 \\
\bottomrule
\end{tabular}%
}
\par\smallskip{\raggedright\footnotesize Values are success rates (\%) over 50 trials per policy and task. G1 is a compact humanoid with Inspire hands, and H2 is a full-size humanoid with Sharpa Wave hands. Bold marks the best result for each task.\par}
\end{table*}

To measure what current humanoid policies can and cannot do in real living spaces, we train representative visuomotor policies on the physically verified demonstrations of Sec.~\ref{sec:method} and report simulation results for six policies and evaluate three of them on the real Unitree G1. Specifically, our experiments address four questions. \textbf{1)} How well do current visuomotor policies complete foundational, long-horizon, and dexterous tasks on the two humanoids? \textbf{2)} How well do these policies generalize to within-scene variations and to unseen scenes? \textbf{3)} Where do policies fail in long-horizon tasks? \textbf{4)} Do simulation-trained policies transfer to the real robot, and does simulation performance predict real-world performance?

\subsection{Experimental Setup}

\noindent\textbf{Tasks and Embodiments.} We evaluate ten tasks that cover the three task groups of Section~\ref{sec:tasks} and both embodiments (Tab.~\ref{tab:simulation_results}).
The seven foundational interaction tasks are fridge opening, cabinet closing, trolley pushing, basket transport, table wiping, chair positioning, and garment collection. Pedal-bin disposal is the long-horizon compositional task in this evaluation. These eight tasks use G1 with Inspire hands. The dexterous manipulation tasks are bimanual bottle opening and bimanual pouring, which use H2 with Sharpa Wave hands. Sec.~\ref{sec:stage_analysis} further analyzes cross-room bottle retrieval on G1 stage by stage.
Each task provides 100 physically verified demonstrations (Sec.~\ref{sec:method}) with randomized object placements and robot initial states. Policies map robot-view images and proprioceptive states to body and hand commands in each robot's native action space.

\noindent\textbf{Baselines.} We compare six visuomotor policies (Tab.~\ref{tab:simulation_results}). Three use imitation learning to predict action sequences. ACT~\citep{zhao2023act} predicts an action chunk with a conditional variational autoencoder, and FM-DiT~\citep{lipman2023flow,peebles2023dit} generates one with a flow-matching transformer. FLASH Policy (FLASH)~\citep{bai2026flash} represents an action trajectory with Legendre polynomials and predicts their coefficients in a single flow-matching step initialized from recent actions. The two vision-language-action (VLA) models, GR00T N1.7~\citep{nvidia2026grootn17} and $\Psi_0$~\citep{wei2026psi0}, build on large-scale pretraining. Fast-WAM~\citep{yuan2026fastwam} is a world action model (WAM) that learns future video dynamics together with actions. Appendix~\ref{supp:exp} describes the policy architectures, training configurations, and action representations.

\noindent\textbf{Evaluation Metrics.} We measure success on held-out trials using task predicates in Sec.~\ref{sec:protocol}. For cross-room bottle retrieval, we report the share of trials completing each stage and the mean task progress.

\begin{table*}[!t]
\centering
\caption{Generalization evaluation in simulation.}
\label{tab:generalization_results}
\footnotesize
\setlength{\tabcolsep}{1.8pt}
\renewcommand{\arraystretch}{1.25}
\definecolor{tabAllFill}{HTML}{E4F2EE}
\setlength{\aboverulesep}{0pt}
\setlength{\belowrulesep}{0pt}
\begin{tabularx}{\textwidth}{l*{3}{*{5}{>{\raggedleft\arraybackslash}X}>{\columncolor{tabAllFill}\raggedleft\arraybackslash}X}}
\toprule
\rowcolor{metabg}
Task & \multicolumn{6}{c}{\mbox{ACT~\citep{zhao2023act}}} & \multicolumn{6}{c}{\mbox{FM-DiT~\citep{lipman2023flow}}} & \multicolumn{6}{c}{\mbox{FLASH~\citep{bai2026flash}}} \\
\noalign{\vskip-\cmidrulewidth}\cmidrule(lr){2-7}\cmidrule(lr){8-13}\cmidrule(lr){14-19}
\rowcolor{metabg}
 & V & S & G & I & C & All & V & S & G & I & C & All & V & S & G & I & C & All \\
\midrule
Cabinet Closing & 67 & 36 & 56 & 60 & 0 & 47.7 & 24 & 8 & 28 & 28 & 0 & 18.7 & 11 & 10 & 16 & 12 & 0 & 10 \\
Trolley Pushing & 23 & 16 & 0 & 36 & 2 & 16.7 & 42 & 18 & 4 & 66 & 2 & 29 & 28 & 2 & 2 & 46 & 0 & 17.7 \\
Basket Transport & 57 & 64 & 18 & 54 & 0 & \textbf{41.7} & 14 & 22 & 4 & 20 & 0 & 12.3 & 2 & 6 & 0 & 30 & 0 & 6.7 \\
Pedal-Bin Disposal & 15 & 4 & 0 & 18 & 0 & 8.7 & 28 & 18 & 26 & 46 & 0 & 24.3 & 6 & 4 & 0 & 16 & 0 & 5.3 \\
Bimanual Pouring & 0 & 0 & 0 & 4 & 0 & 0.7 & 17 & 46 & 0 & 8 & 0 & 14.7 & 4 & 2 & 0 & 12 & 0 & 3.7 \\
\midrule
\rowcolor{metabg}
Task & \multicolumn{6}{c}{\mbox{GR00T N1.7~\citep{nvidia2026grootn17}}} & \multicolumn{6}{c}{\mbox{$\Psi_0$~\citep{wei2026psi0}}} & \multicolumn{6}{c}{\mbox{Fast-WAM~\citep{yuan2026fastwam}}} \\
\noalign{\vskip-\cmidrulewidth}\cmidrule(lr){2-7}\cmidrule(lr){8-13}\cmidrule(lr){14-19}
\rowcolor{metabg}
 & V & S & G & I & C & All & V & S & G & I & C & All & V & S & G & I & C & All \\
\midrule
Cabinet Closing & 70 & 38 & 68 & 70 & 2 & 53 & 74 & 56 & 74 & 62 & 4 & 57.3 & 80 & 62 & 80 & 80 & 14 & \textbf{66} \\
Trolley Pushing & 43 & 44 & 6 & 68 & 18 & 37 & 51 & 26 & 0 & 72 & 0 & 33.3 & 61 & 30 & 0 & 72 & 4 & \textbf{38} \\
Basket Transport & 35 & 34 & 10 & 14 & 0 & 21.3 & 52 & 70 & 16 & 60 & 0 & \textbf{41.7} & 8 & 4 & 0 & 16 & 0 & 6 \\
Pedal-Bin Disposal & 63 & 34 & 74 & 78 & 4 & \textbf{52.7} & 50 & 32 & 64 & 58 & 0 & 42.3 & 32 & 20 & 10 & 48 & 0 & 23.7 \\
Bimanual Pouring & 30 & 28 & 2 & 34 & 40 & 27.3 & 45 & 84 & 4 & 64 & 26 & \textbf{44.7} & 18 & 34 & 0 & 0 & 0 & 11.7 \\
\bottomrule
\end{tabularx}
\par\smallskip{\raggedright\footnotesize Values are success rates (\%). V, S, G, I, and C denote visual, spatial, object-geometry, robot initial-state, and cross-scene variation (Fig.~\ref{fig:generalization}). All is computed over 300 trials (100 for V and 50 each for S, G, I, and C). G1 performs the first four tasks and H2 performs pouring. Bold marks the best All for each task.\par}
\end{table*}

\begin{figure*}[t]
\centering
\includegraphics[width=\textwidth]{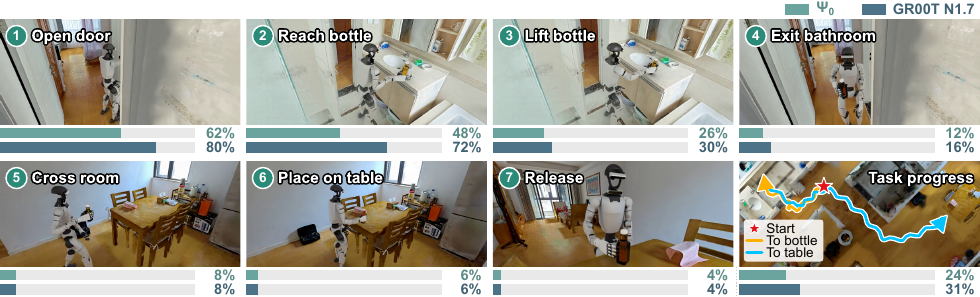}
\vspace{-6mm}
\caption{\textbf{Cross-room evaluation in simulation.}
The seven stages follow G1 from the bathroom door to the dining table. Each bar shows the percentage of 50 trials per policy that completed the indicated stage and all preceding stages. Each policy finished the task in 2 of 50 trials. The bottom-right panel shows the route and mean task progress.}
\label{fig:crossroom}
\end{figure*}
\begin{figure*}[!t]
\centering
\includegraphics[width=\textwidth]{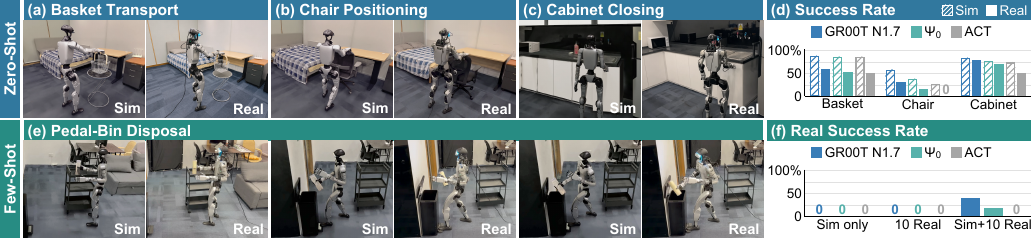}
\vspace{-7mm}
\caption{\textbf{Sim-to-real deployment on Unitree G1.} \textbf{(a)--(c)} Paired views show three foundational tasks in simulation and on the real robot during zero-shot evaluation. \textbf{(d)} Hatched and solid bars show simulated and real success for the same checkpoints. \textbf{(e)} G1 presses the pedal and drops the canister into the bin. \textbf{(f)} Real success over 50 trials per policy is reported for simulation-only training, training on 10 real demonstrations alone, and fine-tuning on those demonstrations after simulation pretraining.}
\label{fig:sim2real}
\end{figure*}

\subsection{Benchmark Results}

Tab.~\ref{tab:simulation_results} shows how success varies with the interaction required on G1. Chair positioning is harder than basket transport for both VLAs and Fast-WAM. All three must grasp the chair and maintain contact while walking, and their success rates range from 28\% to 58\%. All six policies complete the foundational garment collection task more often than the long-horizon pedal-bin disposal task. For the VLAs and Fast-WAM, success ranges from 74\% to 88\% on garment collection and from 42\% to 66\% on pedal-bin disposal, where the robot must hold the lid open with its foot while depositing the object.

On H2, bimanual bottle opening requires coordinated finger contact. ACT succeeds in 78\% of trials, while GR00T N1.7, $\Psi_0$, and Fast-WAM succeed in 10\%, 42\%, and 16\%, respectively. Bimanual pouring also remains challenging, with success ranging from 26\% to 68\% for the latter three models.

\subsection{Generalization}

\noindent\textbf{Within-scene generalization.}
Tab.~\ref{tab:generalization_results} reports four G1 tasks and bimanual pouring on H2. For each policy and task, we run 300 generalization trials covering all subtypes. We allocate 100 trials to visual variation (V) and 50 each to spatial (S), object-geometry (G), robot initial-state (I), and cross-scene (C) variation. On pouring, $\Psi_0$ achieves 84\% success under spatial variation and 64\% under robot initial-state variation, but only 4\% with unseen object geometry. GR00T N1.7 reaches 2\% on unseen pouring geometry, and none of the other four policies succeeds in that setting. On G1, the highest success over all 300 trials is 66\% (Fast-WAM on cabinet closing), and on basket transport, policies that reach 86--88\% under standard evaluation fall to at most 41.7\%.

\noindent\textbf{Cross-scene generalization.}
With the checkpoint frozen and the interaction objects held fixed, GR00T N1.7 and $\Psi_0$ reach 40\% and 26\% success, respectively, on pouring in an unseen scene. On G1, even the most successful policy completes only 9 of 50 trolley-pushing trials (18\%) in an unseen scene. Cross-scene success peaks at 14\% on cabinet closing and 4\% on pedal-bin disposal. None of the six policies transports the basket in the unseen scene.

\subsection{Cross-Room Task Analysis}
\label{sec:stage_analysis}

Cross-room bottle retrieval is our longest task. G1 opens the bathroom door, picks up a bottle, and carries it through the living area to the dining table, spanning seven stages and about 90\,s (Fig.~\ref{fig:crossroom} and Appendix Table~\ref{tab:supp_crossroom_stages}). GR00T N1.7 and $\Psi_0$ both succeed in 2 of 50 trials but fail at different stages. $\Psi_0$ stops at the closed door in 19 trials and drops the bottle while walking in 9. GR00T N1.7 passes the door in 80\% of trials, knocks over or fails to lift the bottle in 21 trials, and stalls while carrying it in 12, reaching higher task progress (31\% \textit{vs.} 24\%). Fewer than one in five trials leave the bathroom, so errors in the first three stages end most trials before the cross-room carrying begins. Both policies thus fail mostly at the door and at the bottle. Cross-room tasks therefore remain challenging for current policies, because a single early failure ends the whole task.

\subsection{Sim-to-Real Deployment}
\label{sec:sim2real}

We deploy simulation-trained GR00T N1.7, $\Psi_0$, and ACT on a real G1 with Inspire hands (Fig.~\ref{fig:sim2real} and Appendix Fig.~\ref{fig:supp_realrobot}). The simulation rates in this deployment study are paired with real trials of the same checkpoints (Appendix Table~\ref{tab:supp_real}). Each real task has a reconstructed simulated counterpart, and each policy is evaluated over 50 real trials per task.

\noindent\textbf{Zero-shot transfer.} 
We select three representative foundational interaction tasks, namely basket transport, chair positioning, and cabinet closing, and train each policy on 100 simulated demonstrations only. GR00T N1.7 and $\Psi_0$ reach 78\% and 70\% real success on cabinet closing and 60\% and 54\% on basket transport, and on all three tasks no policy ranked lower in simulation ranks higher on the real robot. Over the nine policy-task pairs, simulated and real success rates have a Pearson correlation of 0.910 and an MMRV of 0.004, with real success 23.1 percentage points lower on average (Sec.~\ref{sec:protocol}). ACT, which is trained on each task without large-scale pretraining, shows the largest sim-to-real drops on basket transport and cabinet closing.

\noindent\textbf{Few-shot fine-tuning.} In pedal-bin disposal, the robot grasps a canister, steps on the pedal, and drops the canister into the bin. All three policies fail both zero-shot and when trained on 10 real demonstrations only. Fine-tuning the simulation-trained checkpoints on these 10 demonstrations raises success to 40\% for GR00T N1.7 and 20\% for $\Psi_0$. Zero-shot failures mainly come from heading errors that accumulate while walking, missed grasps, and missed pedal presses after off-position stops, so an early error carries over to later stages. Simulated demonstrations thus make a few real demonstrations sufficient for GR00T N1.7 and $\Psi_0$ on this compositional task.

\section{Conclusion}
\label{sec:conclusion}
We presented Humanoid World, a benchmark that brings humanoid loco-manipulation into simulated replicas of real homes and offices, covering whole-body and dexterous tasks on a compact and a full-size humanoid. A coding agent collects physically verified demonstrations stage by stage and reuses validated skills across tasks and embodiments. Our evaluation shows that current policies handle single interactions but remain far from solving long-horizon, dexterous, and cross-scene tasks, and task progress reveals the stages at which they break down. Policies trained on the benchmark transfer to the real robot, zero-shot on foundational tasks and with a few real demonstrations on compositional ones, and their simulated success predicts how they rank in the real world. Humanoid World thus offers a common ground for measuring progress toward humanoids that work in human environments. It also opens the way to studying how humanoid policies scale with data and transfer across embodiments.

\clearpage\setlength{\bibsep}{2.5pt}\bibliographystyle{assets/plainnat}
\bibliography{benchmark_references}

\clearpage
\beginappendix

\section{Real-to-Sim Scene Reconstruction}
\label{supp:recon}
This section details how the scenes of Humanoid World are captured, reconstructed, and evaluated (Sec.~\ref{sec:reconstruction}).

\subsection{Scene Acquisition and Dataset Statistics}
\label{supp:acquisition}
The scenes come from real homes, hotels, restaurants, and offices. Each location is captured with a Hesai Kosmo One spatial camera, which records synchronized LiDAR scans and calibrated images.
All scenes were captured with authorization.

\begin{figure*}[t]
\centering
\includegraphics[width=\textwidth]{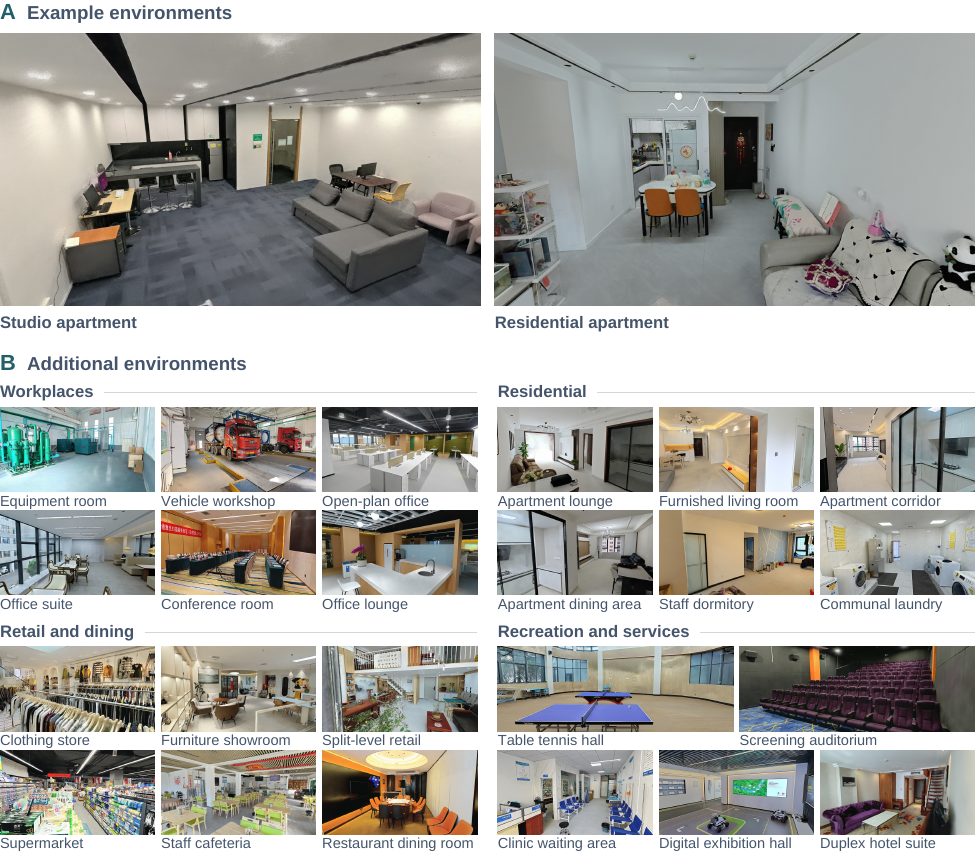}
\caption{\textbf{Example scenes.} \textbf{(A)} Two example environments. \textbf{(B)} Additional environments from workplaces, residences, retail and dining, and recreation and services.}
\label{fig:supp_scenes}
\end{figure*}

Humanoid World contains 50 indoor scenes in four categories (Tab.~\ref{tab:supp_scenes}). Commercial scenes include hotel rooms, restaurants, shops, and showrooms. Office scenes include meeting rooms, classrooms, and open offices. Residential scenes include apartments and dormitories, and industrial scenes include a workshop and an equipment room. Fig.~\ref{fig:supp_scenes} shows example scenes.

\subsection{Visual Reconstruction and Geometric Alignment}
\label{supp:alignment}
Scene appearance is reconstructed with 3D \textit{Gaussian} Splatting (3DGS) from the calibrated images. LiDAR scans provide the metric layout and the collision geometry of static structures such as walls, floors, and fixed furniture. The 3DGS reconstruction is registered to the LiDAR geometry in a shared metric frame. The surfaces that the robot sees therefore coincide with those it contacts during whole-body execution.

Task objects are separated from the static reconstruction and modeled as interactive assets (Sec.~\ref{supp:assets}). Each asset is registered to its reconstructed counterpart, so rendered robot views combine the reconstructed scene and the simulated assets in one metric frame.

\subsection{Reconstruction Fidelity Evaluation}
\label{supp:fidelity}
We render each test view from the 3DGS reconstruction and compare it with the captured image using PSNR, SSIM, and LPIPS over static regions.

\noindent\textbf{Frames.} From the capture trajectory of each scene, we sample 16 test frames uniformly in time. The test frames are disjoint from the frames used to train 3DGS. For each test frame, we render the 3DGS reconstruction from its camera pose and intrinsics and compare it with the captured RGB image.

\noindent\textbf{Mask.} A binary mask keeps the static regions. It removes pixels without valid capture data and pixels of the task objects, which are separated from the static reconstruction (Sec.~\ref{supp:alignment}).

\noindent\textbf{Metrics.} PSNR, SSIM, and LPIPS are computed on the masked rendered and captured images. SSIM uses an $11\times11$ \textit{Gaussian} window, and LPIPS uses AlexNet (v0.1).

\noindent\textbf{Averaging.} Let $\mathcal{F}_s$ denote the set of test frames of scene $s$ and $q_{s,i}$ the value of a metric on frame $i$. As in Sec.~\ref{sec:reconstruction}, we average each metric over the test frames of each scene and then across the 50 scenes with equal weight,
\begin{equation}
\bar{q}_s=\frac{1}{|\mathcal{F}_s|}\sum_{i\in\mathcal{F}_s}q_{s,i},\qquad \bar{q}=\frac{1}{50}\sum_{s=1}^{50}\bar{q}_s.
\end{equation}

\noindent\textbf{Results.} Over the 50 scenes, the reconstructions reach a PSNR of 25.74\,dB, an SSIM of 0.92, and an LPIPS of 0.18. Tab.~\ref{tab:supp_fidelity} gives the means per category. 

\begin{table}[t]
\centering
\caption{\textbf{Visual fidelity by scene category.} Each row averages the per-scene means with equal weight. PSNR is in dB.}
\label{tab:supp_fidelity}
\footnotesize
\begin{tabular}{@{}lcccc@{}}
\toprule
Category & Scenes & PSNR $\uparrow$ & SSIM $\uparrow$ & LPIPS $\downarrow$ \\
\midrule
Commercial & 26 & 25.290 & 0.901 & 0.187 \\
Office & 10 & 26.140 & 0.939 & 0.169 \\
Residential & 12 & 26.340 & 0.945 & 0.174 \\
Industrial & 2 & 25.940 & 0.923 & 0.186 \\
\midrule
All & 50 & 25.740 & 0.920 & 0.180 \\
\bottomrule
\end{tabular}
\end{table}

\begin{table*}[t]
\centering
\caption{\textbf{Scenes.} Names describe the main space of each scene.}
\label{tab:supp_scenes}
\footnotesize
\setlength{\tabcolsep}{4pt}
\begin{tabularx}{\textwidth}{@{}lcX@{}}
\toprule
Category & Count & Scenes \\
\midrule
Commercial & 26 & Supermarket floor, dining area, sofa showroom, split-level commercial space, tiered screening hall, indoor reception space, sales showroom, duplex hotel room, supermarket shelf area, private dining room, dining hall, two-floor interior, multi-floor commercial space, art and furniture showroom, small restaurant, furniture store, reception and service space, clinic waiting area, fabric showroom, clothing store, clothing market, dine-in restaurant, street-side restaurant, barber shop, fresh produce market, hall with side rooms \\
Office & 10 & Office lounge, open office, office space, training classroom, interview room, two office areas, meeting room, workstation area, negotiation room \\
Residential & 12 & Staff dormitory, public laundry room, three furnished apartments, five further apartments, residential lobby, dormitory room \\
Industrial & 2 & Equipment room, vehicle workshop \\
\bottomrule
\end{tabularx}
\end{table*}

\noindent\textbf{Geometric fidelity.} Geometry comes from the Kosmo One scans, whose ranging accuracy is at the millimeter level.

\section{Interactive Assets and Benchmark Specifications}
\label{supp:bench}
This section details the assets, embodiments, tasks, and generalization protocols of Humanoid World (Secs.~\ref{sec:assets} to~\ref{sec:protocol}). It also defines the comparison criteria of Tab.~\ref{tab:comparison}.

\subsection{Interactive Asset Construction and Validation}
\label{supp:assets}
\begin{figure*}[t]
\centering
\includegraphics[width=\textwidth]{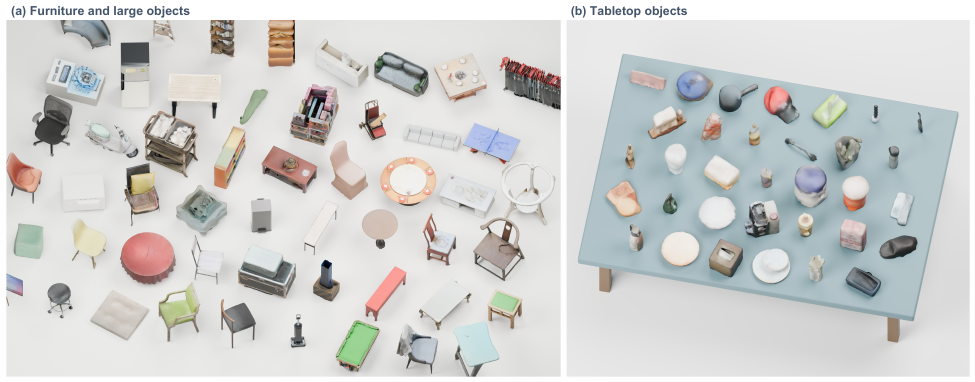}
\caption{\textbf{Example interactive assets.} \textbf{(a)} Furniture and large objects. \textbf{(b)} Tabletop objects.}
\label{fig:supp_assets}
\end{figure*}

Humanoid World provides 1K interactive assets built on the Newton physics engine. They span rigid, articulated, deformable, granular, and liquid materials (Tab.~\ref{tab:supp_assets}). A coding agent builds the collision geometry, joint structure, and material parameters of each asset. Each asset then passes three validation steps before demonstration collection. Fig.~\ref{fig:supp_assets} shows example assets.

\noindent\textbf{Geometric alignment.} The asset is registered to its reconstructed counterpart. Its dimensions and joint ranges are set from measurements of the real object.

\noindent\textbf{Dynamics calibration.} Masses are set from measurements. Contact and joint parameters, such as friction, damping, and articulation resistance, are tuned to match reference real interactions.

\noindent\textbf{Execution tests.} The calibrated model must reproduce the responses required by every task that uses the asset. In popcorn scooping, for example, individual pieces must move under contact, accumulate in the scoop, and spill when unsupported. Rendered observations follow the simulated states.

\begin{table}[t]
\centering
\caption{\textbf{Interactive assets by material.} Examples are taken from the task suite.}
\label{tab:supp_assets}
\footnotesize
\setlength{\tabcolsep}{4pt}
\begin{tabular}{@{}ll@{}}
\toprule
Material & Examples \\
\midrule
Rigid & Basket, bottle, canister \\
Articulated & Fridge, cabinet, pedal bin \\
Deformable & Garments \\
Granular & Popcorn \\
Liquid & Water \\
\bottomrule
\end{tabular}
\end{table}

\subsection{Humanoid Embodiments and Interfaces}
\label{supp:embodiment}
Humanoid World includes two humanoids (Tab.~\ref{tab:supp_robots}). Unitree G1 is a compact humanoid with Inspire hands, which have six active degrees of freedom (DoF) per hand. Unitree H2 is a full-size humanoid with Sharpa Wave hands, which have 22 active DoF per hand.
During demonstration generation, SONIC handles locomotion and balance on G1, and H2 uses hybrid control (Sec.~\ref{supp:control}).

Policies observe robot-view images together with body and hand proprioceptive states. They output body and hand commands in the native action space of each robot (Sec.~\ref{supp:data}). On G1, the body command is a SONIC motion token, and each Inspire hand takes six normalized joint commands, the same interface as on the real robot (Sec.~\ref{supp:real_setup}). On H2, the policy outputs absolute position targets for the 31 body joints and the 44 joints of both Sharpa hands, in radians.

\noindent\textbf{Policy execution on H2.} Each query returns one action chunk (Tab.~\ref{tab:supp_training}), and the body and hand joints track their targets through joint-level position control. As during demonstration generation, the torso is supported in stationary tabletop tasks.

\subsection{Task Suite}
\label{supp:tasks}
\begin{figure*}[tp]
\centering
\includegraphics[width=\textwidth]{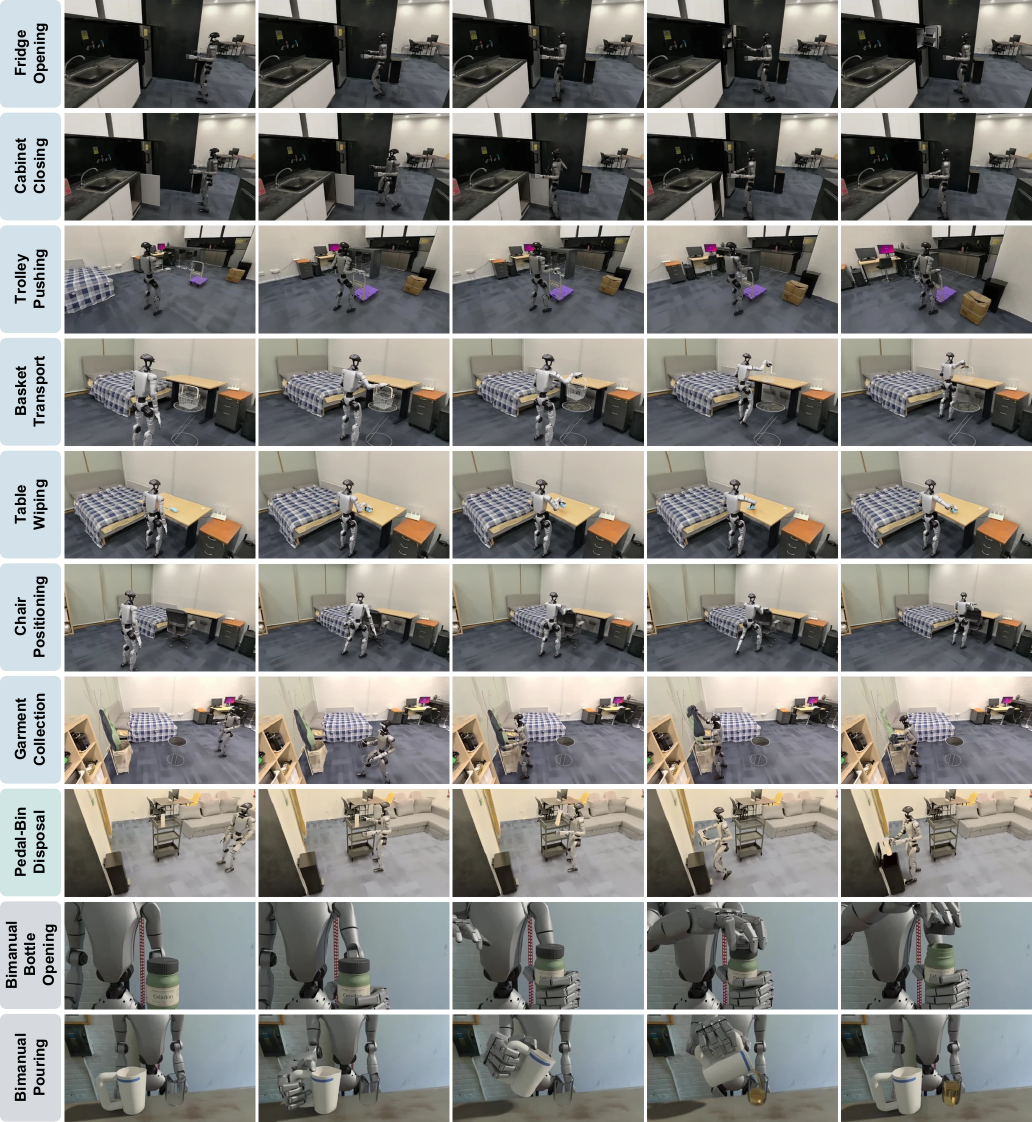}
\caption{\textbf{Simulated executions of the evaluated tasks.} Each row shows five frames of one task in simulation, covering the ten tasks of Tab.~\ref{tab:simulation_results}.}
\label{fig:supp_sim}
\end{figure*}

The suite contains 100 tasks in three categories. There are 40 foundational interaction tasks, 40 long-horizon compositional tasks, and 20 dexterous manipulation tasks. The long-horizon tasks comprise 38 within-room and 2 cross-room tasks. The dexterous tasks comprise bimanual manipulation, in-hand manipulation, and dexterous tool-use tasks. Sec.~\ref{supp:skills} defines the ten skill families shown in Fig.~\ref{fig:task_suit}(A). Tab.~\ref{tab:supp_tasks} lists the tasks evaluated in Sec.~\ref{sec:experiments}. Fig.~\ref{fig:supp_sim} shows the first ten tasks in simulation.

\begin{table*}[t]
\centering
\caption{\textbf{Skill families.} The families follow Fig.~\ref{fig:task_suit}(A).}
\label{tab:supp_skills}
\footnotesize
\setlength{\tabcolsep}{4pt}
\begin{tabularx}{\textwidth}{@{}rl>{\raggedright\arraybackslash}X>{\raggedright\arraybackslash}p{0.34\textwidth}@{}}
\toprule
\# & Family & Definition & Example tasks \\
\midrule
1 & Pick-and-Place & Grasping an object and moving it to a target pose. & Floor retrieval, basket transport, cup-on-tray placement, shelf box retrieval \\
2 & Whole-Body Carrying & Lifting a heavy, bulky, or orientation-constrained load and carrying it to a target location. & Tray serving, tile box shelving, floorboard bundle shoulder-carrying, potted plant carrying \\
3 & Push \& Pull & Pushing or pulling a wheeled or sliding object along the floor. & Trolley pushing, chair positioning, shopping cart pushing, IV stand pushing \\
4 & Articulation & Opening or closing a hinged or sliding part of a fixture to a target joint position. & Fridge opening, cabinet closing, drawer opening, sliding door opening \\
5 & Switch Operation & Pressing or turning a control to set a device to a target state. & Light switching, microwave knob turning, faucet lever closing \\
6 & Dexterous Manipulation & Performing fine-grained hand-object interaction through bimanual manipulation, in-hand manipulation, or tool use. & Bimanual bottle opening (bimanual), light-bulb installation (in-hand), hammering and floor-scrubber operation (tool use) \\
7 & Deformable Manipulation & Grasping a soft object whose shape changes under contact and moving it to a target configuration. & Garment collection, blanket draping, towel hanging, cushion transfer \\
8 & Foot \& Leg Interaction & Pressing or pushing an object with a foot or leg while maintaining balance. & Pedal-bin opening, leg door pushing, barber chair pedal pumping, foot rag wiping \\
9 & Traversal & Moving the whole body through a narrow passage or over steps without collision. & Parcel carrying through a doorway, bag carrying through a hallway, auditorium step climbing \\
10 & Dynamic Manipulation & Manipulating an object that is already moving. & Conveyor belt sorting \\
\bottomrule
\end{tabularx}
\end{table*}

\begin{table}[t]
\centering
\caption{\textbf{Evaluated tasks.} FI, LH, and DM denote foundational interaction, long-horizon compositional, and dexterous manipulation. The first ten tasks form Tab.~\ref{tab:simulation_results}.}
\label{tab:supp_tasks}
\footnotesize
\setlength{\tabcolsep}{3pt}
\begin{tabular}{@{}rlll@{}}
\toprule
\# & Task & Category & Robot \\
\midrule
1 & Fridge Opening & FI & G1 \\
2 & Cabinet Closing & FI & G1 \\
3 & Trolley Pushing & FI & G1 \\
4 & Basket Transport & FI & G1 \\
5 & Table Wiping & FI & G1 \\
6 & Chair Positioning & FI & G1 \\
7 & Garment Collection & FI & G1 \\
8 & Pedal-Bin Disposal & LH (within-room) & G1 \\
9 & Bimanual Bottle Opening & DM (bimanual) & H2 \\
10 & Bimanual Pouring & DM (tool use) & H2 \\
11 & Cross-Room Bottle Retrieval & LH (cross-room) & G1 \\
\bottomrule
\end{tabular}
\end{table}

\subsection{Skill Families}
\label{supp:skills}
The ten foundational interactions in Fig.~\ref{fig:task_suit}(A) define the skill families of the task suite (Tab.~\ref{tab:supp_skills}). A foundational interaction task has one primary goal and belongs to one family. A long-horizon compositional task combines several foundational interactions and is labeled once with each family it uses, as the colors in Fig.~\ref{fig:task_suit}(C) show. The family does not depend on whether the robot walks or stands during contact, or acts at floor level, at tabletop height, or higher.

\noindent\textbf{Long-horizon labels.} Pedal-bin opening is a Foot \& Leg Interaction task, and pedal-bin disposal (Pick, Pedal-Press \& Drop) adds Pick-and-Place. Load, Push \& Unload is labeled Pick-and-Place and Push \& Pull, although Pick-and-Place occurs both before and after the push. In cross-room bottle retrieval (Fetch \& Cross Rooms), the robot opens the bathroom door (Articulation), lifts the bottle, carries it out through the bathroom doorway (Traversal), and places it on the dining table (Pick-and-Place), following the stages in Tab.~\ref{tab:supp_crossroom_stages}.

\subsection{Task Definitions and Success Predicates}
\label{supp:predicates}
Each task specifies a language instruction, a scene with its objects and fixtures, an embodiment, and a distribution of initial robot and object states. It also defines ordered skill stages with completion predicates and a task-level success predicate. Predicates are evaluated on simulator states, such as object poses, articulation states, and contacts. A trial succeeds when the task-level predicate holds. Task progress counts the stages completed in order before the first stage fails (Sec.~\ref{supp:metrics}).

Tab.~\ref{tab:supp_crossroom_stages} gives the stages of cross-room bottle retrieval as an example. Bimanual pouring succeeds when at least 150\,mL of the initial 250\,mL of water is in the cup, at most 10\,mL is spilt, and the kettle is released upright.

\begin{table}[t]
\centering
\caption{\textbf{Stages of cross-room bottle retrieval.} A stage is completed when its predicate holds and all earlier stages are completed. The last stage gives task success.}
\label{tab:supp_crossroom_stages}
\footnotesize
\setlength{\tabcolsep}{4pt}
\begin{tabular}{@{}rlp{0.56\columnwidth}@{}}
\toprule
\# & Stage & Completion predicate \\
\midrule
1 & Open door & The bathroom door is open by at least 30$^\circ$ \\
2 & Reach bottle & A hand touches the bottle \\
3 & Lift bottle & The bottle is lifted by 3\,cm and held for 0.5\,s \\
4 & Exit bathroom & The bottle is carried out of the bathroom \\
5 & Cross room & The bottle is carried past halfway to the dining table \\
6 & Place on table & The bottle stands upright on the dining table \\
7 & Release & The hand releases the bottle \\
\bottomrule
\end{tabular}
\end{table}

\subsection{Generalization Benchmark Protocols}
\label{supp:protocols}
Generalization tests keep the task goal, success predicate, and policy checkpoint fixed (Fig.~\ref{fig:generalization}). The policy is evaluated in closed loop, and each category is evaluated separately. Tab.~\ref{tab:supp_variations} gives the design for pedal-bin disposal, in which the robot picks up a chip canister from a trolley, walks to the pedal bin, steps on the pedal to open the lid, and drops the canister in.

\noindent\textbf{Visual variation.} The visual trials cover seven types. They dim the scene, add static furniture along the path, change the floor texture, add color casts, overexpose the images, add image noise with blur, and change the pitch of the head and chest cameras together.

\noindent\textbf{Spatial variation.} The robot starts from a shifted and rotated pose, or the pedal bin and the canister are moved along their supporting surfaces.

\noindent\textbf{Geometric variation.} Geometric trials replace the task object with held-out instances of different shapes and sizes that preserve its function. In pedal-bin disposal, the canister is replaced by a taller instance with 1.5 times the height or a wider instance with 1.3 times the diameter, and its collision geometry, mass, and inertia are updated accordingly.

\noindent\textbf{Robot initial-state variation.} At the start of each trial, the joint configuration of the robot is perturbed while the base pose stays fixed. Depending on the task, the perturbation covers the arms, wrists, and fingers. In pedal-bin disposal, five shoulder and elbow offsets are added to the ready pose.

\noindent\textbf{Cross-scene variation.} The task is evaluated in the unseen reconstructed scene, while the interaction objects stay the same as in training, namely the trolley, the canister, and the pedal bin. The unseen scene differs substantially from the training scene in appearance and surrounding furniture. Training demonstrations for each task come from one scene. On pedal-bin disposal, GR00T N1.7 reaches 4\% success in the unseen scene, and the other evaluated policies record no successes (Tab.~\ref{tab:generalization_results}).

\begin{table}[t]
\centering
\caption{\textbf{Generalization design for pedal-bin disposal.} Each row gives one variation. Head and chest cameras are pitched together.}
\label{tab:supp_variations}
\footnotesize
\setlength{\tabcolsep}{4pt}
\begin{tabular}{@{}l>{\raggedright\arraybackslash}p{0.72\columnwidth}@{}}
\toprule
Category & Variation \\
\midrule
Visual & Dimming with linear gain 0.25, 0.30, 0.35 \\
 & Static furniture along the path, three sets \\
 & Wood, tile, and red-carpet floor \\
 & Cool, warm, and green color cast \\
 & Overexposure by $+2$\,EV \\
 & Image noise of 10/255 with blur \\
 & Camera pitch of $+12^\circ$, $-12^\circ$ \\
\midrule
Spatial & Robot start shifted by 0.30--0.35\,m and turned by $\pm15^\circ$ \\
 & Pedal bin moved along the wall by $+30$, $-30$, $-20$\,cm \\
 & Canister moved along the trolley top by $+9$, $-9$, $-6$\,cm \\
\midrule
Geometry & Taller canister, height $\times1.5$ \\
 & Wider canister, diameter $\times1.3$ \\
\midrule
Initial state & Right arm raised forward by $30^\circ$ \\
 & Left arm raised forward by $30^\circ$ \\
 & Both elbows flexed by $30^\circ$ \\
 & Both arms abducted by $20^\circ$ \\
 & Mixed shoulder and elbow offset \\
\midrule
Cross-scene & Unseen reconstructed scene \\
\bottomrule
\end{tabular}
\end{table}

\subsection{Criteria for Benchmark Comparison}
\label{supp:criteria}
Tab.~\ref{tab:comparison} compares Humanoid World with existing benchmarks. Entries follow the paper and project page of each benchmark. We define each column below.

\noindent\textbf{Tasks} is the number of tasks released with the benchmark.

\noindent\textbf{Bipedal loco-manipulation} marks benchmarks whose tasks require a legged humanoid to walk while it manipulates objects.

\noindent\textbf{Real-scene reconstruction} describes how the static scene is reconstructed from real images or scans. Appearance gives the method for scene visuals, such as 3DGS. Geometry gives the source of collision geometry, such as LiDAR scans.

\noindent\textbf{Multi-humanoid} marks benchmarks with more than one humanoid embodiment.

\noindent\textbf{Dexterous manipulation DoF} is the number of actuated finger DoF per hand. Entries marked 3-Finger use three-fingered hands.

\noindent\textbf{Non-rigid} lists the non-rigid materials that robots physically interact with, namely deformable, granular, and liquid materials.

\noindent\textbf{Demonstrations} gives how training demonstrations are produced. Teleoperation means that human operators control the robot. Automatic generation means that a fixed procedure produces the demonstrations, such as demonstration augmentation or motion planning. Agentic generation means that a coding agent writes, verifies, and refines the programs that produce the demonstrations.

\noindent\textbf{Generalization} marks within-scene variation and cross-scene tests on held-out scenes.

\noindent\textbf{Bipedal sim-to-real} gives how simulation-trained policies are deployed on a real legged humanoid that walks while it manipulates objects. Zero-shot uses no task-specific real data. Few-shot first trains on simulated demonstrations and then fine-tunes on a few real ones. Co-training mixes real and simulated demonstrations from the start of training.

\section{Implementation Details of Agentic Demonstration Generation}
\label{supp:gen}
This section describes the implementation of Humanoid Composer introduced in Sec.~\ref{sec:method} (Fig.~\ref{fig:generation}). The coding agents are Codex 6 Astra and Claude Opus 5.5.

\subsection{Skill Planning and Composition}
\label{supp:planning}
\noindent\textbf{Stage plans.} Given a task instruction, the agent divides the task into interaction stages. Each stage specifies target objects, limb actions, and spatial relationships.

\noindent\textbf{Human2Sim2Humanoid priors.} Egocentric and exocentric human videos, such as those of Ego-Exo4D and EgoDex, can be given to the agent as optional priors. In egocentric views, hand pose estimation gives the wrist pose and finger keypoints in each frame. The wrist pose shows the approach direction, and the finger keypoints show the grasp configuration and contact regions. In exocentric views, SMPL body estimation gives the pelvis pose and body joint rotations in each frame, which show body posture and limb coordination. The SMPL motion is then retargeted to robot joint poses. The human skeleton is first scaled to the robot's size. Inverse kinematics then finds joint angles that match the pelvis, wrist, and foot poses within joint limits. The agent uses the retargeted motion to initialize skill parameters, which are then refined in simulation. The priors mainly reduce the number of refinement iterations.

\noindent\textbf{Skill library.} Skills and execution records are stored in a shared library as Markdown documents that the agent reads and edits. Each skill specifies its inputs, applicability conditions, executable code, and verification criteria. Existing skills are adapted to the target embodiment, and missing ones are generated as code.

\noindent\textbf{Composition.} Skills are composed into programs under kinematic, reachability, and collision constraints. Humanoid interactions often require concurrent actions across limbs. In pedal-bin disposal, for example, the foot keeps the pedal pressed while the hand moves the grasped object above the opening.

\subsection{Whole-Body Control and Physical Verification}
\label{supp:control}

\noindent\textbf{Whole-body control on G1.} SONIC handles locomotion and balance. It takes a planner command for walking and standing, or a whole-body reference solved by inverse kinematics (IK) for actions such as pressing a pedal. Long-range arm motions follow collision-free paths planned by cuRobo, and short approaches are solved by IK.

\noindent\textbf{Whole-body control on H2.} H2 uses hybrid control. For locomotion and balance, we train a whole-body controller similar to SONIC. Its upper-body control is not precise enough for dexterous manipulation, so PD controllers drive both arms and hands instead. The manipulating arm follows IK joint references, and the hands receive joint position targets from finger-level skills. In stationary tabletop tasks, the torso is supported.

\noindent\textbf{Physical verification.} Each stage is verified on simulator states. Completion checks test whether the stage objective is achieved, and transition checks test whether the next stage can start, for example whether a grasp encloses the object or a released object has settled. A failed check returns the failed stage and its physical state to the agent.

\subsection{Refinement, Screening and Data Collection}
\label{supp:screening}
\noindent\textbf{Refinement.}
Vision-language models (VLMs), the same models as the coding agents, review multi-view keyframes rendered at 2\,fps. They report awkward postures, long pauses, and poor limb coordination. The agent then revises the code or parameters of the failed stage. Each revision is first tested on the configuration that caused the failure and then across randomized configurations. It is accepted only if it improves overall success without reducing success on previously validated interactions. Accepted repairs and failure records enter the library, and measurable quality issues become screening criteria.

\noindent\textbf{Screening.} A validated program is fixed and run in parallel under randomized object placements and robot initial states. Screening metrics are computed directly from rigid-body poses and joint states recorded at 30\,Hz, so screening needs no rendering. Only rollouts that pass are rendered, and their camera views are checked for rendering failures. A human reviewer then spot-checks the retained trajectories.

\noindent\textbf{Yield.} About 10\% of rollouts pass screening overall, and the pass rate varies across tasks. For example, it is 34.1\% for fridge opening, 6.5\% for cabinet closing, and 2\% for a microwave task. It is about 50\% for bimanual pouring and bimanual bottle opening and about 30\% for light-bulb installation.

\section{Experimental Implementation Details}
\label{supp:exp}
This section gives the checkpoints, data, training configurations, and metrics behind Sec.~\ref{sec:experiments}.

\subsection{Policy Architectures and Checkpoints}
\label{supp:policies}
The standard simulation comparison reports six policies from three families. Each model keeps its own architecture and preprocessing.

\noindent\textbf{Traditional imitation-learning policies.} ACT predicts action chunks with a transformer trained as a conditional variational autoencoder. We use a latent of 32 dimensions, a hidden size of 512, four encoder layers, seven decoder layers, and a KL weight of 10. Its ResNet-18 image encoder is initialized from ImageNet, and the rest is trained from scratch. FM-DiT is a flow-matching policy whose diffusion transformer has four blocks, a width of 384, and eight heads, with conditioning through adaptive layer normalization. It predicts chunks of 16 actions from the state and from the features of both cameras, which share one ResNet-18 encoder initialized from ImageNet. The rest is trained from scratch, and the checkpoint keeps an exponential moving average of the weights. FLASH~\citep{bai2026flash} fits Legendre coefficients to action chunks and uses recent action history to initialize the flow. For FLASH, each camera has its own ResNet-18. We train these encoders from scratch with GroupNorm and apply ImageNet normalization to the input images.

\noindent\textbf{Vision-language-action models.} GR00T N1.7 is fine-tuned from its 3B base checkpoint, including the language model, the vision encoder, the projector, and the action head. $\Psi_0$ is fine-tuned from its public checkpoint for SONIC-based control. Its action-head blocks are loaded, while the input and output projections are re-initialized for our state and action dimensions. Its vision-language backbone is tuned with layer-wise learning rates, and its flow-matching action head is trained in full.

\noindent\textbf{World action model.} Fast-WAM uses the Wan2.2-TI2V-5B video backbone and initializes the backbone of its 1.02B-parameter action expert from the video weights. Both experts are fine-tuned, while the video autoencoder and the text encoder stay frozen.

\subsection{Demonstration Data and Action Representation}
\label{supp:data}
\noindent\textbf{Demonstrations.} Demonstrations are recorded at 30\,Hz with $480\times640$ images and randomized object placements and robot initial states. Programs and verifiers use privileged simulator states, including object poses, articulation states, and contacts. The recorded demonstrations contain only robot-view images, proprioceptive states, and the commanded actions. Each policy is trained on 100 demonstrations per task.

\noindent\textbf{Observations.} Policies use the head and chest cameras. The proprioceptive state contains joint positions and the projected gravity direction, without joint velocities. It has 44 dimensions, namely 29 body joints, six joints per hand, and three for gravity. Policies observe only the current frame.

\noindent\textbf{Actions.} Actions are absolute, not deltas. The action has 76 dimensions, namely a 64-dimensional SONIC motion token and six commands per hand. Each model normalizes actions and states with its own scheme, using bounds for ACT and $\Psi_0$, per-dataset statistics for GR00T N1.7, and minimum and maximum values for Fast-WAM.

\noindent\textbf{Augmentation.} All policies share one augmentation scheme. Images receive color, small geometric, local lighting, and sensor perturbations, and body joint positions in the state receive a small bias and noise.

\subsection{Training Configurations}
\label{supp:training}
Tab.~\ref{tab:supp_training} summarizes the training settings for the six policies in the standard simulation evaluation.

\begin{table*}[t]
\centering
\caption{\textbf{Training configurations.} LR denotes learning rate. For $\Psi_0$, the three learning rates apply to the action head and projector, the vision encoder, and the language model. ACT and FM-DiT use one tenth of the listed LR for the image encoder. FLASH trains its image encoders at the listed LR.}
\label{tab:supp_training}
\footnotesize
\setlength{\tabcolsep}{3pt}
\begin{tabular}{@{}l*{6}{l}@{}}
\toprule
 & ACT & FM-DiT & FLASH & GR00T N1.7 & $\Psi_0$ & Fast-WAM \\
\midrule
Image size & $168\times224$ & $168\times224$ & $168\times224$ & $256\times256$ & $270\times480$ & $224\times224$ per camera \\
Action chunk & 16 & 16 & 16 & 16 & 30 & 16 \\
Optimizer & AdamW & AdamW & AdamW & AdamW & AdamW & AdamW \\
LR & $10^{-4}$ & $10^{-4}$ & $10^{-4}$ & $10^{-4}$ & $10^{-4}$, $10^{-5}$, $10^{-6}$ & $10^{-4}$ \\
LR schedule & Cosine & Cosine & Cosine & Cosine & Cosine & Cosine \\
Warmup & 200 steps & 500 steps & 500 steps & 5\% & 2.5\% & 5\% \\
Weight decay & $10^{-6}$ & $10^{-6}$ & $10^{-6}$ & $10^{-5}$ & $10^{-6}$ & $10^{-2}$ \\
Global batch & 512 & 512 & 512 & 512 & 512 & 512 \\
Steps & 4000 & 60000 & 12000 & 4000 & 4000 & 6000 \\
Denoising steps & -- & 10 & 1 & 4 & 10 & 10 \\
\bottomrule
\end{tabular}
\end{table*}

\subsection{Evaluation Metrics and Reproducibility}
\label{supp:metrics}

\noindent\textbf{Success rate and task progress.} Success rate is the fraction of trials in which the task-level success predicate holds within the allotted time. Task progress is the fraction of stages that a trial completes in order before its first stage failure, averaged over trials.

\noindent\textbf{Trials.} Standard simulation evaluation uses 50 trials per policy--task pair, with only small initial-pose perturbations over the same range used to generate expert demonstrations. For each pair evaluated for generalization, we run 300 additional trials covering all subtypes, with 100 trials for V and 50 each for S, G, I, and C (Tab.~\ref{tab:generalization_results}). Policies share the same held-out initial states and random seeds within each simulation setting. Real-robot evaluation uses 50 trials per pair (Sec.~\ref{supp:real_protocol}). Simulation pauses while views are rendered and the policy infers.

\noindent\textbf{Sim-to-real agreement.} Let $S_{\pi,t}$ and $R_{\pi,t}$ denote the simulated and real success rates of policy $\pi\in\Pi$ on task $t\in\mathcal{T}$. We report their \textit{Pearson} correlation, their mean absolute difference, and the mean maximum rank violation of \mbox{SIMPLER}
\begin{equation}
\mathrm{MMRV}=\frac{1}{|\mathcal{T}|}\sum_{t\in\mathcal{T}}\frac{1}{|\Pi|}\sum_{\pi\in\Pi}\max_{\pi'\in\Pi}\,v_{\pi\pi'}^{t}\,\big|R_{\pi,t}-R_{\pi',t}\big|,
\end{equation}
where $v_{\pi\pi'}^{t}=\mathbb{I}\big[(S_{\pi,t}<S_{\pi',t})\neq(R_{\pi,t}<R_{\pi',t})\big]$.

\section{Additional Benchmark Results and Analysis}
\label{supp:results}
\label{supp:crossroom}
Cross-room bottle retrieval is the longest task of the benchmark (Sec.~\ref{sec:stage_analysis}). G1 opens the bathroom door, picks up a bottle, carries it through the living area, and places it on the dining table, so the task spans connected rooms and seven stages. Each stage depends on the previous one, and an early failure ends the trial. Most failures occur before the bottle is lifted, in 37 trials for $\Psi_0$ and 35 for GR00T N1.7. $\Psi_0$ most often never touches the door, while GR00T N1.7 most often knocks the bottle over. After lifting, the long carry exposes a second failure mode, as $\Psi_0$ drops the bottle and GR00T N1.7 stalls while carrying it. Current policies thus fail both at the precise interactions that start the task and during the long carry that follows.

\section{Real-World Deployment Details}
\label{supp:real}
This section details the real-robot experiments of Sec.~\ref{sec:sim2real}.

\subsection{Robot Setup and Sim-to-Real Alignment}
\label{supp:real_setup}

Real experiments use a Unitree G1 with Inspire hands. We align simulation with the real robot in dynamics, control, perception, and scene.

\noindent\textbf{Dynamics.} Simulation uses the 29-DoF G1 model of Unitree (rev 1.0), the same model that SONIC uses, with the Inspire hands attached. Rotor armatures and torque limits follow the actuator configuration of SONIC, and joint friction follows the official per-motor values of Unitree. Replaying real loco-manipulation episodes in simulation with these friction values reduces the heading error against the real robot.

\noindent\textbf{Control.} Simulation and the real robot run the same SONIC v1.1 controller with the same deployment gains $k_p$ and $k_d$. Inspire hand commands use the same six-dimensional normalized interface. In both settings, the policy is queried every 0.4\,s, and SONIC decodes the motion token every 20\,ms.

\noindent\textbf{Perception.} The policy sees the head and chest RealSense D455 cameras in both settings. Camera poses start from the CAD placement, and the head camera pitch is adjusted to match real images. Intrinsics follow the nominal D455 specification.

\noindent\textbf{Scene.} Each real task scene is reconstructed in simulation (Sec.~\ref{supp:alignment}), and its interaction objects are modeled from measured dimensions and masses (Sec.~\ref{supp:assets}).

\subsection{Real-Robot Evaluation Protocol}
\label{supp:real_protocol}
\begin{figure*}[t]
\centering
\includegraphics[width=\textwidth]{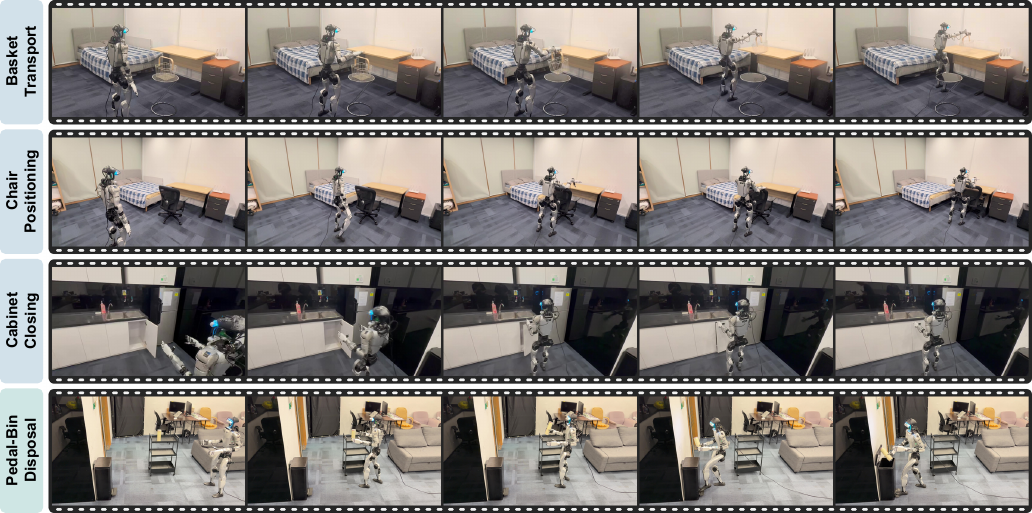}
\caption{\textbf{Real-robot executions on G1.} Each row shows five frames from one real trial of basket transport, chair positioning, cabinet closing, and pedal-bin disposal.}
\label{fig:supp_realrobot}
\end{figure*}

The real tasks are basket transport, chair positioning, cabinet closing, and pedal-bin disposal. Each real task has a reconstructed simulated counterpart (Fig.~\ref{fig:sim2real}). The same checkpoint is evaluated in simulation and on the real robot, with matched initial-state distributions and equivalent success criteria. Each policy is evaluated over 50 real trials per task. Fig.~\ref{fig:supp_realrobot} shows real-robot executions of the four tasks.

\subsection{Zero-Shot and Few-Shot Evaluation}
\label{supp:fewshot}
\noindent\textbf{Zero-shot.} For basket transport, chair positioning, and cabinet closing, each policy is trained on simulated demonstrations only and deployed without real data.

\noindent\textbf{Few-shot.} Pedal-bin disposal compares three training settings. Sim only trains on the 100 simulated demonstrations. 10 Real trains on 10 real demonstrations only. Sim+10 Real first trains on the simulated demonstrations and then fine-tunes that checkpoint on the 10 real ones.

Tab.~\ref{tab:supp_real} lists all real-robot results. It also gives the simulated success of pedal-bin disposal, which Fig.~\ref{fig:sim2real} does not show.

\begin{table}[t]
\centering
\caption{\textbf{Real-robot success on G1 with Inspire hands (\%).} Sim and Real evaluate the same checkpoint in simulation and on the real robot. The upper rows train on 100 simulated demonstrations and deploy zero-shot. The lower rows train pedal-bin disposal on 10 real demonstrations only, or on the simulated ones followed by fine-tuning on the 10 real ones.}
\label{tab:supp_real}
\footnotesize
\setlength{\tabcolsep}{2.8pt}
\begin{tabular}{@{}l*{6}{c}@{}}
\toprule
 & \multicolumn{2}{c}{GR00T N1.7} & \multicolumn{2}{c}{$\Psi_0$} & \multicolumn{2}{c}{ACT} \\
\cmidrule(lr){2-3}\cmidrule(lr){4-5}\cmidrule(l){6-7}
Task & Sim & Real & Sim & Real & Sim & Real \\
\midrule
Basket transport & 88 & 60 & 86 & 54 & 86 & 50 \\
Chair positioning & 58 & 30 & 38 & 16 & 26 & 0 \\
Cabinet closing & 84 & 78 & 76 & 70 & 74 & 50 \\
Pedal-bin disposal & 66 & 0 & 64 & 0 & 16 & 0 \\
\midrule
Pedal-bin, 10 Real & -- & 0 & -- & 0 & -- & 0 \\
Pedal-bin, Sim+10 Real & -- & 40 & -- & 20 & -- & 0 \\
\bottomrule
\end{tabular}
\end{table}

\subsection{Sim-to-Real Agreement and Failure Analysis}
\label{supp:agreement}
\noindent\textbf{Agreement.} Over the nine policy--task pairs of the three zero-shot tasks, the \textit{Pearson} correlation is 0.910, the MMRV is 0.004, and real success is 23.1 percentage points lower on average (Sec.~\ref{supp:metrics}). Per task, the MMRV is 0.013 on basket transport, 0 on chair positioning, and 0 on cabinet closing.

\noindent\textbf{Failures from limited pretraining.} ACT, which lacks large-scale pretraining, shows the largest drop on the real robot on basket transport and cabinet closing. GR00T N1.7 and $\Psi_0$ degrade less on the same tasks.

\noindent\textbf{Failures from locomotion drift.} On pedal-bin disposal, zero-shot failures stem mainly from locomotion errors of the whole-body controller. Although the body model, joint friction, and controller gains are aligned (Sec.~\ref{supp:real_setup}), real locomotion still deviates slightly from simulation, and the tracking error of the controller adds to this deviation. The resulting drift remains small in straight walking but accumulates in heading and position along the diagonal path to the pedal bin, so the robot stops with an offset from the intended stance. Both the canister grasp and the pedal press require precise placement of the hand and the foot, so this offset causes missed grasps and missed pedal presses, and early errors propagate to subsequent stages. The other three tasks are less sensitive to this drift.

\noindent\textbf{Failures from difficult grasps.} Among the three zero-shot tasks, chair positioning has the lowest success both in simulation and on the real robot. Its thin backrest is difficult to grasp, and the robot must walk forward while moving the chair.

\noindent\textbf{Few-shot adaptation.} Training on the 10 real demonstrations alone yields no success for any policy on pedal-bin disposal, whereas fine-tuning the simulation-trained checkpoints on the same demonstrations reaches 40\% for GR00T N1.7 and 20\% for $\Psi_0$. For GR00T N1.7 and $\Psi_0$, the 10 real demonstrations thus help only on top of simulation pretraining.

\end{document}